%% file: main.tex
\documentclass[10pt,twocolumn,letterpaper]{article}
\usepackage[pagenumbers]{cvpr}
\input{preamble}
\makeatletter
\renewcommand{\paragraph}{\@startsection{paragraph}{4}{\z@}%
  {2.5ex \@plus .5ex \@minus .2ex}{-1em}%
  {\normalfont\normalsize\bfseries}}
\makeatother
\input{sections/figures}
\definecolor{cvprblue}{rgb}{0.21,0.49,0.74}
\usepackage[pagebackref,breaklinks,colorlinks,allcolors=cvprblue]{hyperref}
\title{Ortho2Policy: Two-Step 3D Manipulation through Orthogonal Coarse-to-Fine Generation}
\author{Hanlin Chen \qquad Jinyi Pang \qquad
  Huaidong Zhang\thanks{Corresponding author.} \qquad Yi Xie\\
  South China University of Technology}
\hypersetup{pdftitle={Ortho2Policy: Two-Step 3D Manipulation through Orthogonal Coarse-to-Fine Generation},
  pdfauthor={Hanlin Chen, Jinyi Pang, Huaidong Zhang, Yi Xie}}
\begin{document}
\maketitle
\input{sections/abstract}
\overviewfigure
\input{sections/introduction}

\input{sections/related_work}
\input{sections/method}
\input{sections/experiments}
\input{sections/conclusion}
\input{sections/llm_usage}
{\small
\bibliographystyle{ieeenat_fullname}
\bibliography{references}
}
\onecolumn
\appendix
\numberwithin{equation}{section}
\renewcommand{\theHequation}{derivation.\thesection.\arabic{equation}}
\input{sections/derivations}
\clearpage
\input{sections/simulation_protocol}
\clearpage
\input{sections/supplement_real_robot}
\clearpage
\input{sections/supplement_results}

\end{document}

%% file: preamble.tex
\usepackage[T1]{fontenc}
\usepackage{graphicx}
\usepackage{amsmath,amssymb,amsthm}
\usepackage{booktabs}
\usepackage{multirow}
\usepackage{mathtools}
\usepackage{xspace}
\makeatletter
\@ifl@t@r\fmtversion{2020/10/01}{}{%
  \renewcommand\LenToUnit[1]{\strip@pt\dimexpr#1\relax}}
\makeatother
\newcommand{\method}{Ortho2Policy\xspace}
\newcommand{\E}{\mathbb{E}}
\newcommand{\R}{\mathbb{R}}
\newcommand{\Normal}{\mathcal{N}}
\newcommand{\sg}{\operatorname{sg}}
\newcommand{\KL}{D_{\mathrm{KL}}}
\newcommand{\norm}[1]{\left\lVert#1\right\rVert}
\newcommand{\Frob}[1]{\lVert#1\rVert_F}

%% file: sections/figures.tex
\newcommand{\overviewfigure}{%
\begin{figure}[t]
  \centering
  \includegraphics[width=.86\columnwidth]{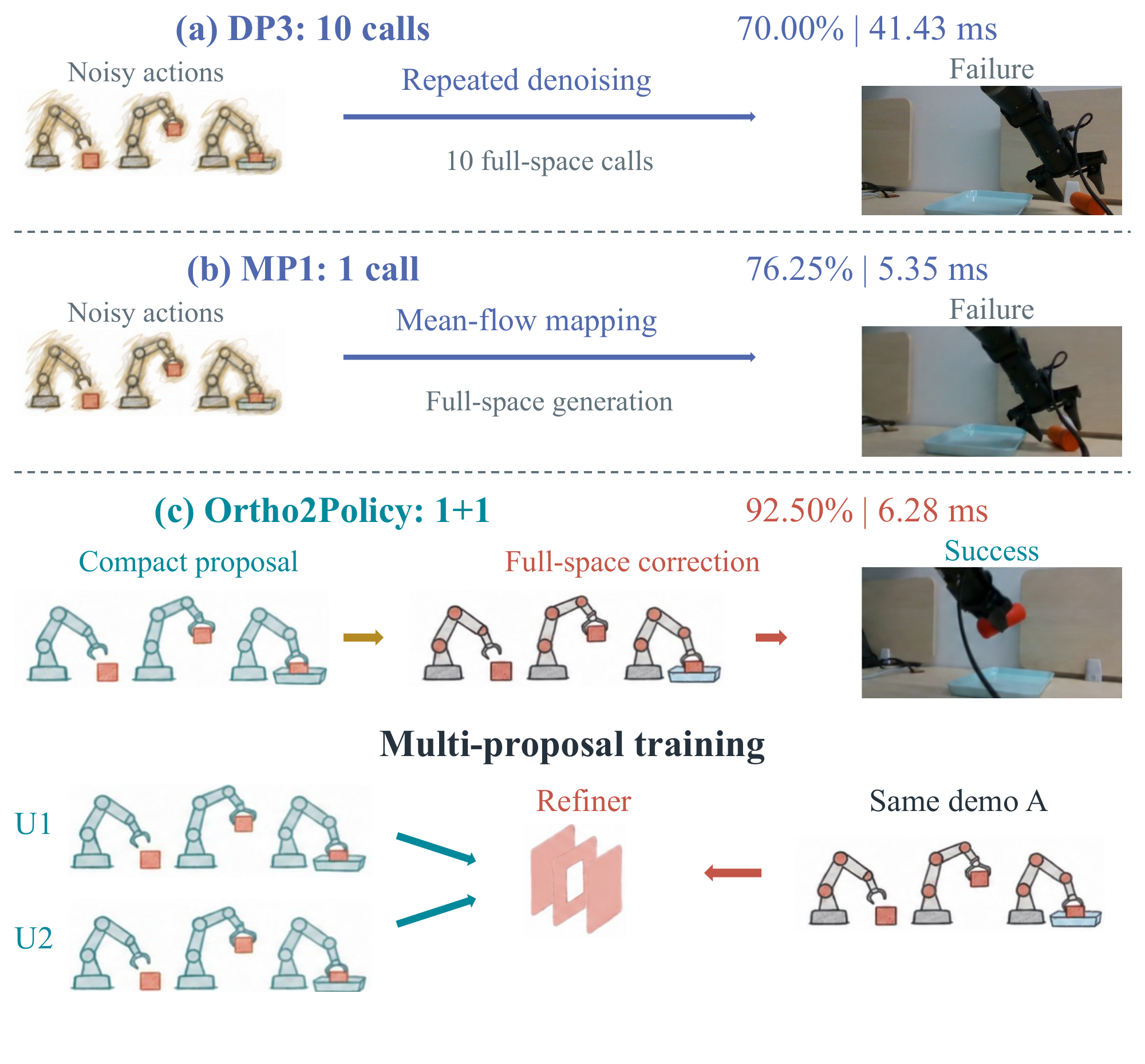}
  \caption{\textbf{Action generation and real-world examples.} (a)~DP3 uses ten denoising calls. (b)~MP1 generates a chunk in one evaluation. (c)~\method uses a compact proposal and full-space correction, with multi-proposal training and $1+1$ inference. Photos show PiPER policy rollouts. Numbers report mean success and forward P50 across four PiPER tasks (Table~\ref{tab:real_robot}).}
  \label{fig:overview}
\end{figure}}

\newcommand{\performancefigure}{%
\begin{figure}[t]
  \centering
  \includegraphics[width=\columnwidth,trim=0 10bp 0 20bp,clip]{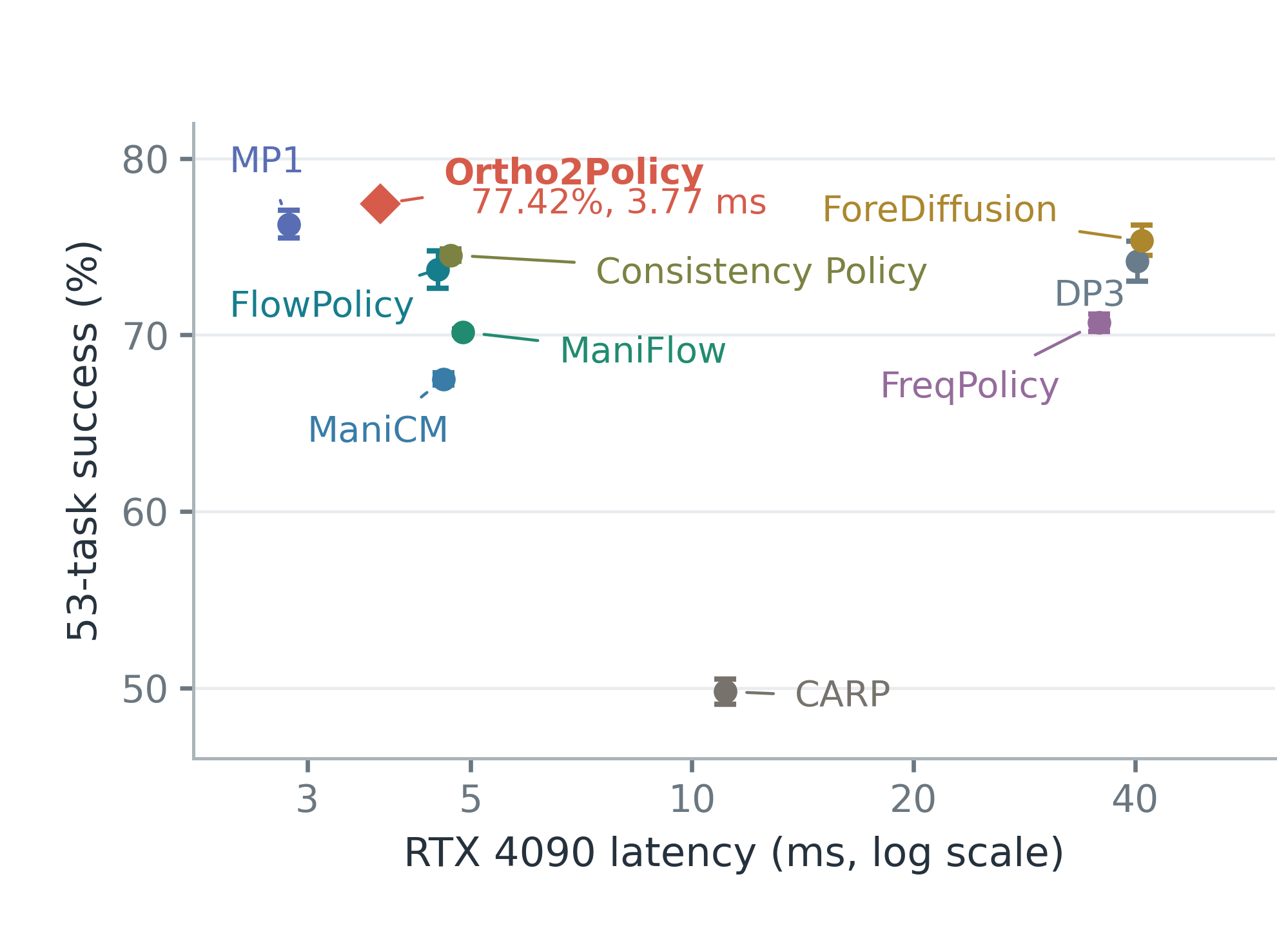}
  \caption{\textbf{Quality and inference cost.} Success and RTX~4090 latency across ten methods on 53 tasks. Error bars: three-training-seed standard deviations.}
  \label{fig:performance}
\end{figure}}

\newcommand{\frameworkfigure}{%
\begin{figure*}[t]
  \centering
  \includegraphics[width=\textwidth,height=0.440\textwidth]{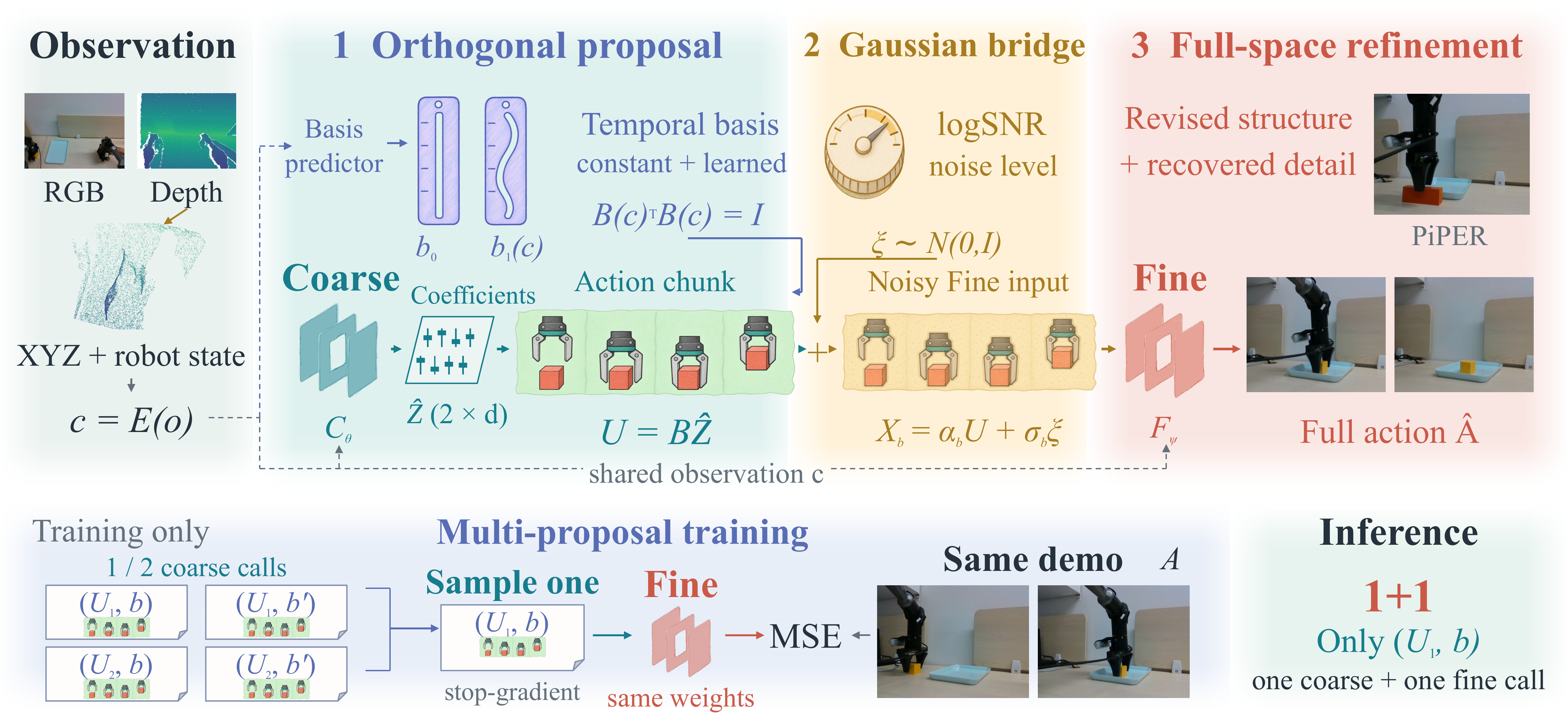}
  \caption{\textbf{Ortho2Policy framework.} Gripper sequences depict the proposed action chunk $U$ and its noisy bridge input. (1) Decode $U=B\hat Z$. (2) Apply Gaussian bridging. (3) Refine in full action space. Training samples one/two-call proposals at $b$ or its fine continuation $b'$, with the same expert $A$. Inference uses only $(U_1,b)$: one coarse and one fine call. Photos show PiPER policy rollouts for illustration.}
  \label{fig:framework}
\end{figure*}}

\newcommand{\trainingdiversityfigure}{%
\begin{figure}[t]
  \centering
  \includegraphics[width=\columnwidth]{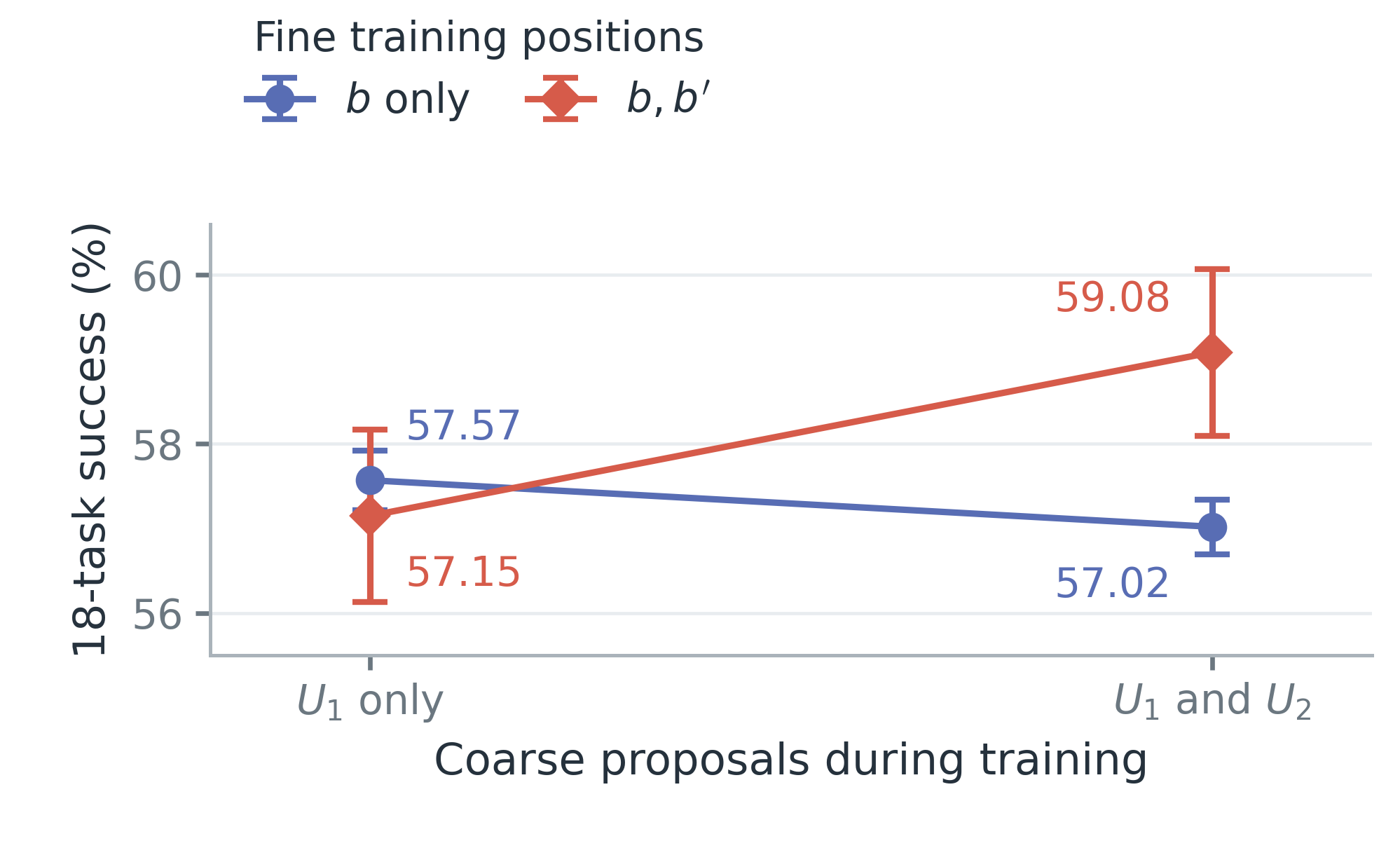}
  \caption{\textbf{Training diversity at fixed inference cost.} We vary coarse proposals ($U_1$ only or $U_1,U_2$) and fine-training positions ($b$ only or $b,b'$). Every variant deploys fixed $1+1$ inference. Mean and sample standard deviation over three training seeds on the fixed 18-task panel, 200 episodes per task and seed.}
  \label{fig:training_diversity}
\end{figure}}

\newcommand{\subspacecorrectionfigure}{%
\begin{figure}[t]
  \centering
  \includegraphics[width=\columnwidth]{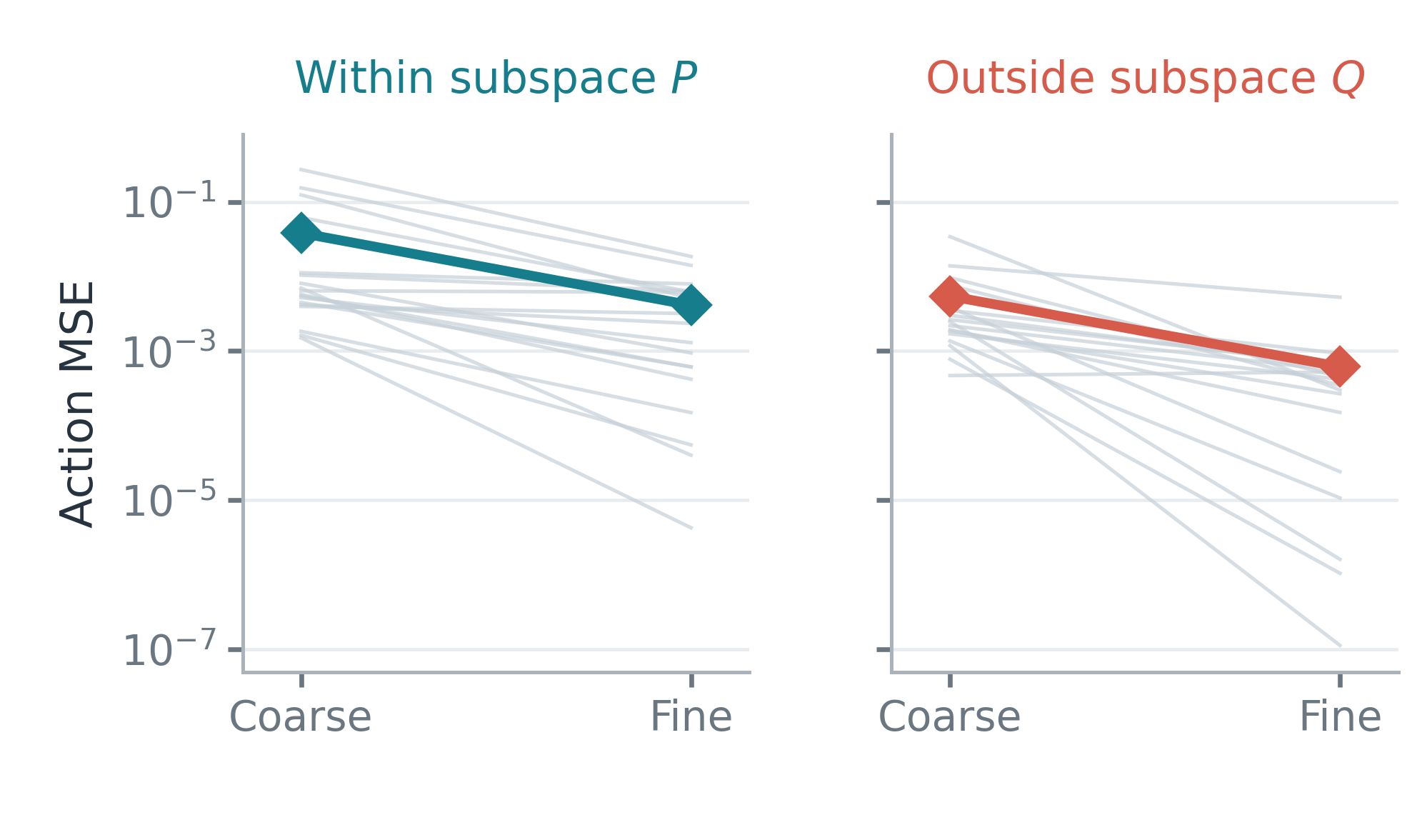}
  \caption{\textbf{Fine correction within and beyond the proposal subspace.} Normalized action MSE from coarse to fine in $P=BB^\top$ (left) and $Q=I-P$ (right). Gray lines track individual tasks; colored lines give arithmetic means over the 18-task, training-seed-1 held-out audit. Vertical axes are logarithmic.}
  \label{fig:subspace_correction}
\end{figure}}

\newcommand{\robotsetupfigure}{%
\begin{figure}[tb]
  \centering
  \includegraphics[width=\columnwidth]{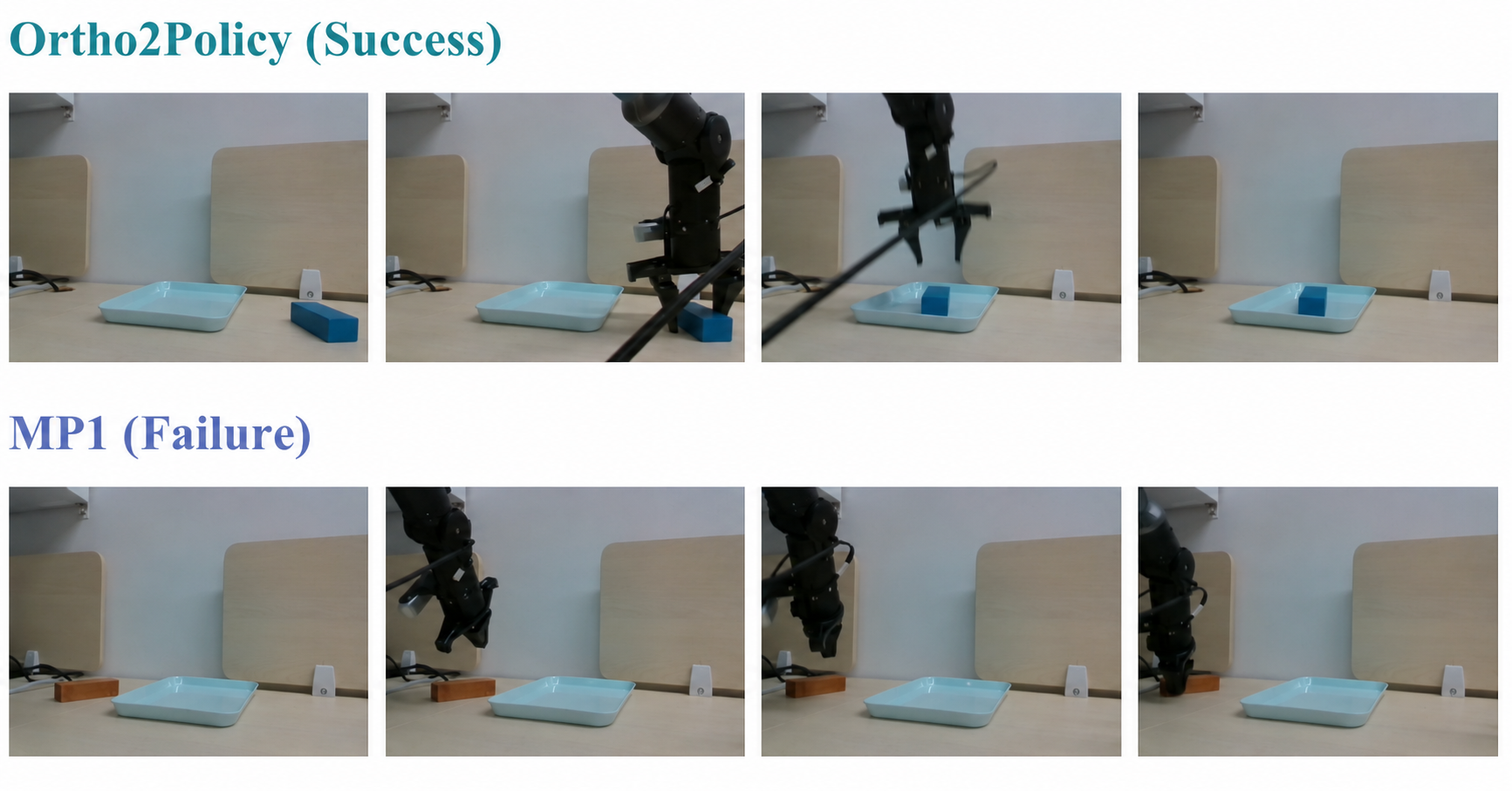}
  \caption{\textbf{Cuboid-placement task examples.} Top: successful placement by \method; bottom: an unsuccessful attempt by MP1. Chronological keyframes run left to right.}
  \label{fig:piper_setup}
\end{figure}}

\newcommand{\robottasksfigure}{%
\begin{figure*}[t]
  \centering
  \includegraphics[width=\textwidth]{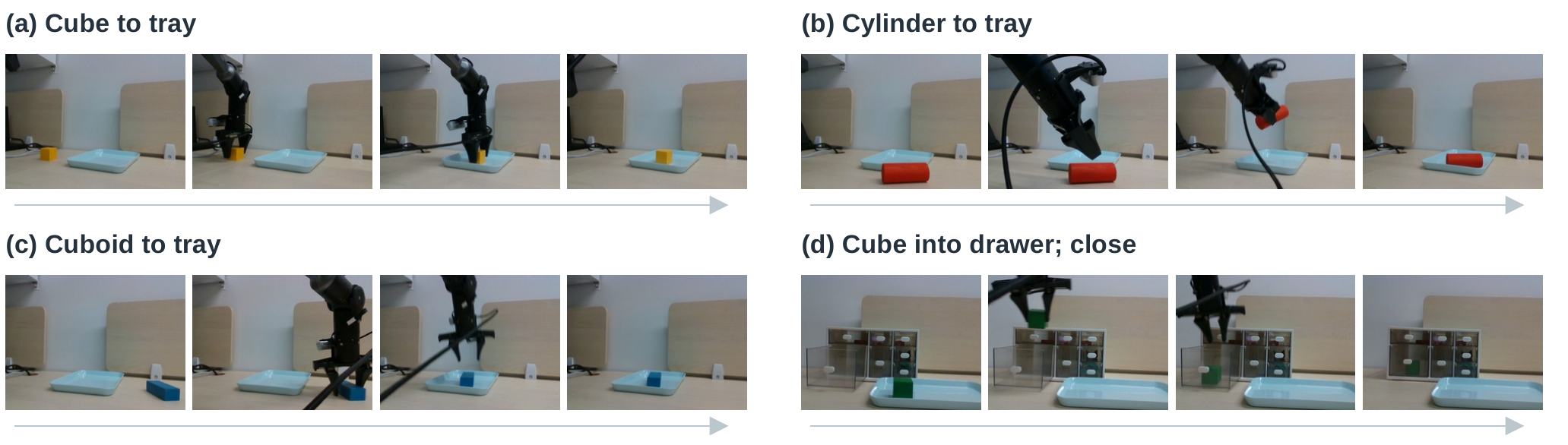}
  \caption{\textbf{Four real-world manipulation tasks.} Left-to-right keyframes from one policy rollout per task: (a) cube, (b) cylinder, and (c) cuboid to tray; (d) cube into drawer, then close.}
  \label{fig:piper_tasks}
\end{figure*}}

%% file: sections/abstract.tex
\begin{abstract}

Point-cloud-conditioned robotic manipulation requires both coherent action sequences and precise execution. Iterative denoising offers repeated correction at increased inference cost, whereas one-step generation must resolve action structure and execution details in a single mapping. We introduce \method, a two-step policy that retains an explicit correction stage by decoupling compact proposal generation from full-space refinement. An observation-conditioned orthogonal temporal basis organizes the proposal into a constant component and a learned motion shape. A Gaussian bridge transfers this proposal to the fine denoiser at a prescribed log signal-to-noise ratio. We derive an exact decomposition of its conditional discrepancy into coefficient estimation and omitted-subspace errors, connecting representation learning to the correction required by the fine stage. During training, the fine denoiser learns from one- and two-evaluation coarse proposals at two noise positions, all supervised by the same expert action. The resulting squared-loss decomposition couples target reconstruction with agreement across proposal choices. Deployment uses one coarse call and one fine call. Across 53 Meta-World and Adroit tasks, \method achieves an average success score of $77.42\pm0.38\%$ over three training seeds, the highest mean among the compared methods, with an inference latency of $3.77$\,ms on an RTX~4090.
Code is available at \href{https://github.com/genius-horse/Ortho2Policy}{github.com/genius-horse/Ortho2Policy}.
\end{abstract}

%% file: sections/introduction.tex
\section{Introduction}

Visual imitation learning acquires manipulation skills from expert demonstrations~\cite{florence2022ibc}. Point-cloud-conditioned policies map scene geometry and robot states to short action sequences for grasping, placement, and tool use. Action chunks support coherent, closed-loop execution~\cite{zhao2023act,chi2024umi}, while multimodal models represent different expert behaviors~\cite{shafiullah2022bet}. Diffusion Policy~\cite{chi2023diffusion} models action distributions through denoising, and 3D Diffusion Policy (DP3)~\cite{ze2024dp3} adds compact point-cloud representations. The robot executes part of each chunk and replans from updated observations. DP3 requires ten denoising calls (Fig.~\ref{fig:overview}(a)). In simulation, it takes $40.26$\,ms per chunk (Table~\ref{tab:main}).

Recent methods reduce this cost through consistency learning and flow-based one-step generation~\cite{lu2024manicm,prasad2024consistency,zhang2025flowpolicy,wang2025onedp,sheng2026mp1}. MP1 generates a chunk in one mean-flow evaluation (Fig.~\ref{fig:overview}(b)). In simulation, it achieves strong performance at low latency (Table~\ref{tab:main}). A single full-space mapping, however, must establish action structure and resolve execution details together. For physical manipulation, the relevant objective is not only to produce a chunk quickly, but to complete the intended interaction reliably. This motivates a different use of a small evaluation budget: \emph{can two complementary calls retain explicit correction while approaching one-step inference speed?}

To address this problem, we introduce \method, which first generates a compact proposal and then corrects it in the full action space. As shown in Fig.~\ref{fig:overview}(c), the first stage predicts coefficients in an observation-conditioned orthogonal temporal basis to capture a coherent action structure in a compact space. A constant component captures the action level, while a learned shape component models short-horizon variation conditioned on the observed scene. To transfer the proposal to the full-space denoiser, we construct a Gaussian bridge at a prescribed logSNR. The bridge uses the decoded proposal as its signal and introduces schedule-defined noise in the full action space. We derive an exact decomposition of its conditional discrepancy from an expert-centered kernel into coefficient estimation and omitted-subspace errors. This connects coefficient quality and basis coverage to the correction required by the fine stage.

In the second stage, the fine denoiser performs full-space correction to recover execution details and revise the proposed action structure. To strengthen correction, we introduce multi-proposal demonstration supervision: the fine denoiser learns from varied coarse proposals and fine noise positions, all supervised by the same expert action. An exact squared-loss decomposition reveals that this shared-target supervision couples target reconstruction with agreement across proposal choices. Deployment requires only one coarse call and one fine call, improving physical task completion at near-one-step speed (Table~\ref{tab:real_robot}).

Our main contributions are summarized as follows:
\begin{enumerate}
    \item We introduce an observation-conditioned orthogonal proposal--correction architecture that assigns complementary action representations to two denoiser evaluations.
    \item We derive an exact bridge-error decomposition connecting coefficient estimation, representation coverage, and full-space correction.
    \item We develop multi-proposal demonstration supervision that enriches training while preserving fixed $1+1$ inference.
    \item We evaluate \method on 53 simulated and four physical manipulation tasks: $77.42\pm0.38\%$ in simulation at $3.77$\,ms, and $92.50\%$ physical success, $16.25$ points above MP1.
\end{enumerate}

%% file: sections/related_work.tex
\section{Related Work}
\paragraph{3D visuomotor policies.}
Point-set encoders~\cite{qi2017pointnet} and 3D policies based on voxels~\cite{shridhar2023peract}, virtual views~\cite{goyal2023rvt}, or adaptive feature fields~\cite{gervet2023act3d} exploit scene geometry for manipulation. Diffusion Policy~\cite{chi2023diffusion} models conditional action distributions through denoising, while DP3~\cite{ze2024dp3} conditions action generation on compact point-cloud features and robot state. 3D Diffuser Actor~\cite{ke2025diffuser} uses a 3D denoising transformer, RISE~\cite{wang2024rise} combines sparse 3D encoding with action diffusion, and EquiBot~\cite{yang2025equibot} incorporates similarity-equivariant structure. ForeDiffusion~\cite{xie2026forediffusion} adds predicted future-view representations and a future-observation consistency objective. For diffusion-based policies, repeated full-space denoising adds inference latency. \method retains DP3's point-cloud/state interface while assigning compact proposal generation and full-space correction to two calls.

\paragraph{Few-step action generation.}
DDIM~\cite{song2021ddim} and DPM-Solver~\cite{lu2022dpmsolver} accelerate sampling; progressive distillation~\cite{salimans2022progressive}, consistency models~\cite{song2023consistency}, and shortcut models~\cite{frans2025shortcut} learn larger generation steps. Flow matching~\cite{lipman2023flow}, rectified flow~\cite{liu2023rectified}, and MeanFlow~\cite{geng2025meanflow} parameterize transport for efficient generation. In robotics, ManiCM~\cite{lu2024manicm}, Consistency Policy~\cite{prasad2024consistency}, and OneDP~\cite{wang2025onedp} distill policies for few-step inference. FlowPolicy~\cite{zhang2025flowpolicy} and ManiFlow~\cite{yan2025maniflow} use consistency-based flow training. MP1~\cite{sheng2026mp1} learns interval-averaged velocity for one-step action generation, while OMP~\cite{fang2026omp} adds directional alignment. These approaches accelerate full-space generation. Rather than further reducing the call count, \method assigns two calls complementary roles: compact proposal generation and full-space correction, targeting accurate task completion at a similarly small inference budget.

\paragraph{Structured action representations.}
Action structure can be organized at different levels. ChainedDiffuser~\cite{xian2023chained} combines keypose prediction with diffusion of connecting trajectories. CARP~\cite{gong2025carp} learns multiscale action tokens and generates them through next-scale autoregression. Su et al.'s FreqPolicy~\cite{su2025freqpolicy} enforces frequency-domain feature consistency, while Zhong et al.'s FreqPolicy~\cite{zhong2025freqpolicy} progressively generates hierarchical frequency components. Rather than prescribing token scales or frequency components, \method learns an observation-conditioned orthogonal temporal basis within each short action chunk. Gaussian bridging connects the compact proposal to unrestricted full-space correction, addressing both coefficient estimation and omitted-subspace errors. Multi-proposal demonstration supervision strengthens this fixed two-call path during training.

%% file: sections/method.tex
\begingroup
\setlength{\abovedisplayskip}{7pt plus 1pt minus 2pt}
\setlength{\belowdisplayskip}{7pt plus 1pt minus 2pt}
\setlength{\abovedisplayshortskip}{0pt plus 1pt}
\setlength{\belowdisplayshortskip}{4pt plus 1pt minus 1pt}
\section{Method}
\label{sec:method}
\frameworkfigure

\subsection{Problem Setup and Design}
Let $o$ contain two consecutive point clouds and robot states, and let $c=E(o)$ denote their encoded condition. We predict a normalized action chunk $A\in\R^{H\times d}$, where $H=4$ is the horizon and $d$ is the action dimension. The controller executes rows $1,2,3$ under zero-based indexing, aligned to the last observation frame, and then replans. Diffusion time is indexed by $t$ and is distinct from the action-time rows of $A$. Our forward-noise convention is
\begin{equation}
 q_t(X\mid A)=\Normal(\alpha_t A,\sigma_t^2 I),\quad
 \alpha_t^2+\sigma_t^2=1,\quad
 \lambda_t=\log\frac{\alpha_t^2}{\sigma_t^2},
 \label{eq:noise}
\end{equation}
where matrices are vectorized when used as Gaussian means, and $\lambda_t$ is logSNR~\cite{ho2020ddpm,song2021sde,kingma2021vdm}.

Figure~\ref{fig:framework} shows our basis predictor $B_\phi(c)$, coefficient denoiser $C_\theta$, and full-action denoiser $F_\psi$. Both denoisers predict clean samples. The coarse stage establishes action structure in a compact temporal space, and the fine stage corrects it in the original action space. A Gaussian bridge connects the stages. Multi-proposal supervision trains the fine model on different outputs of the same coarse generator, while inference uses one coarse and one fine evaluation.

\subsection{Observation-Conditioned Action Basis}
\label{sec:basis}
The coarse model generates $r=2$ temporal coefficients per action coordinate rather than all $H=4$ time entries. This concentrates the first call on a short-horizon structure while preserving all $H$ entries in the fine output. The basis acts along action time: every joint or end-effector coordinate shares its temporal columns but has its own coefficients. We retain a constant component for the action level and learn a scene-dependent shape for its temporal variation. The basis $B=B_\phi(c)\in\R^{H\times r}$ satisfies $B^\top B=I_r$ by construction. Define $b_0=\mathbf{1}/\sqrt{H}$ and a fixed orthonormal basis $C\in\R^{H\times(H-1)}$ for the zero-mean temporal subspace, so $C^\top C=I$ and $\mathbf{1}^\top C=0$~\cite{boyd2018vmls,golub2013matrix}. A small observation-conditioned network produces
\begin{equation}
 q_\phi(c)=\frac{v_\phi(c)+e_1}{\norm{v_\phi(c)+e_1}_2},\qquad
 B_\phi(c)=[\,b_0,\ Cq_\phi(c)\,],
 \label{eq:basis}
\end{equation}
where $v_\phi(c),e_1\in\R^{H-1}$ and $e_1$ is the first coordinate vector. The final layer of $v_\phi$ is initialized to zero. For $H=4$, the initial columns are $\mathbf{1}/2$ and $(-3,-1,1,3)^\top/\sqrt{20}$, so each proposal coordinate starts as a constant level plus a linear trend. Training adapts the second column to the observation.

The columns of $B$ are orthogonal because $Cq_\phi$ is zero-mean, and both columns have unit norm. The associated projectors and demonstration coefficients are
\begin{equation}
 P=BB^\top,\quad Q=I_H-P,\quad Z^*=B^\top A.
 \label{eq:projection}
\end{equation}
A coarse prediction $\widehat Z\in\R^{r\times d}$ decodes to $U=B\widehat Z$. Since $B^\top Q=0$,
\begin{align}
 A-U &= B(Z^*-\widehat Z)+QA, \nonumber\\
 \Frob{A-U}^2
 &=\Frob{Z^*-\widehat Z}^2+\Frob{QA}^2.
 \label{eq:decomposition}
\end{align}
The first term is coefficient estimation error; the second is the part of the demonstration not represented by the chosen subspace. This is the orthogonal reconstruction identity~\cite{boyd2018vmls,golub2013matrix}, applied to our action representation. The two losses therefore serve different purposes: improving coefficient prediction reduces error within the chosen subspace, while adapting the basis reduces what that subspace omits. The fine stage predicts the \emph{full} action so that it can correct both. Even exact coefficients recover only $PA$, whereas the desired output can also contain $QA$.

The learned column can represent non-monotone short-horizon variation, adapting the proposal's temporal shape to the observation. Section~\ref{sec:structure_exps} compares this representation with a fixed basis and a full-rank coarse model.

\subsection{A LogSNR-Parameterized Gaussian Bridge}
\label{sec:bridge}
The decoded proposal must become an input to a full-space, noise-conditioned denoiser. We specify that input with the forward kernel in Eq.~\eqref{eq:noise} at a fixed bridge position $b$, and train the fine denoiser on this same construction:
\begin{equation}
 X_b=\alpha_b U+\sigma_b\xi,\qquad
 \xi\sim\Normal(0,I_{Hd}).
 \label{eq:bridge}
\end{equation}
Here $\alpha_b$ and $\sigma_b$ come directly from the diffusion schedule. Conditional on the observation and proposal, the bridge has mean $\alpha_bU$ and covariance $\sigma_b^2I_{Hd}$. The proposal supplies the signal, and the schedule specifies the noise in every action direction. Projecting the bridge gives
\begin{equation}
 PX_b=\alpha_b U+\sigma_bP\xi,\qquad QX_b=\sigma_bQ\xi.
 \label{eq:bridge_split}
\end{equation}
Thus the bridge carries the proposed structure in $P$ and supplies stochastic input in both $P$ and $Q$. The observation-conditioned fine denoiser then learns how to turn this input into the complete demonstration action. Its output is unrestricted: it can revise the proposed structure as well as reconstruct the omitted component.

For a fixed demonstration $A$ and proposal $U$, compare the proposal-centered and expert-centered kernels, which have the same covariance. The standard Gaussian KL formula~\cite{cover2006information} and Eq.~\eqref{eq:decomposition} yield
\begin{multline}
 \KL\!\left(q_b(\cdot\mid U)\,\|\,q_b(\cdot\mid A)\right)
 =\frac{e^{\lambda_b}}{2}\Frob{U-A}^2 \\
 =\frac{e^{\lambda_b}}{2}
 \left(\Frob{\widehat Z-Z^*}^2+\Frob{QA}^2\right).
 \label{eq:bridge_kl}
\end{multline}
Equation~\eqref{eq:bridge_kl} shows how coefficient error and omitted action content affect the fine input. For a fixed pair $(U,A)$, higher logSNR retains a stronger proposal signal and increases sensitivity to its error; lower logSNR attenuates both. We use the same bridge position $b=25$ across tasks and vary it in the sensitivity study. The fine model is trained on this bridge construction using proposals sampled from the coarse model.

\subsection{Multi-Proposal Demonstration Supervision}
\label{sec:training}
\paragraph{Coefficient and representation learning.}
For $t_c$ sampled uniformly from two coarse noise positions $\{t_a,t_a'\}$, form $Z_{t_c}=\alpha_{t_c}Z^*+\sigma_{t_c}\epsilon_c$, with standard Gaussian $\epsilon_c$. We supervise
\begin{align}
 \mathcal L_Z&=\E\frac{\Frob{C_\theta(Z_{t_c},t_c,c)-Z^*}^2}{rd},\nonumber\\
 \mathcal L_{\mathrm{repr}}&=\E\frac{\Frob{QA}^2}{Hd}.
 \label{eq:coarse_loss}
\end{align}
The basis receives gradients through both terms, including the dependence of $Z^*$ on $B$. Its selection is guided by demonstration reconstruction. These losses use corrupted expert coefficients; the fine-stage training inputs below instead use sampled proposals.

\paragraph{Proposals from the deployed generator.}
We train the fine model on sampled coarse predictions. For either denoiser $G$, let $\widehat x=G(x_t,t,c)$ and define the deterministic DDIM-style continuation~\cite{song2021ddim}
\begin{equation}
 T^G_{s\leftarrow t}(x_t)=
 \alpha_s\Pi_G(\widehat x)
 +\sigma_s\frac{x_t-\alpha_t\widehat x}{\sigma_t}.
 \label{eq:ddim}
\end{equation}
$\Pi_G$ clips the clean estimate to its sample bounds. Coefficient bounds are induced by the action bounds and $B$, as derived in Appendix~\ref{app:training}.

Starting from the same $\eta\sim\Normal(0,I_{rd})$, construct
\begin{align}
 \widehat Z_1 &=\Pi_C(C_\theta(\eta,t_a,c)), & U_1&=B\widehat Z_1,\nonumber\\
 \widehat Z_2 &=\Pi_C(C_\theta(T^C_{t_a'\leftarrow t_a}(\eta),t_a',c)),
 &U_2&=B\widehat Z_2.
 \label{eq:proposals}
\end{align}
$U_1$ and $U_2$ are proposals after one and two evaluations of the same coarse model. We sample $K$ uniformly from $\{1,2\}$ to train the fine model on both.

This creates structured variation in the fine input. Applying the equal-covariance calculation to the two proposals gives
\begin{equation}
 \KL\!\left(q_b(\cdot\mid U_1)\,\|\,q_b(\cdot\mid U_2)\right)
 =\frac{e^{\lambda_b}}{2}\Frob{\widehat Z_1-\widehat Z_2}^2.
 \label{eq:proposal_kl}
\end{equation}
The equality uses $U_i=B\widehat Z_i$ and $B^\top B=I_r$. Proposal choice changes the bridge mean within the learned subspace, with its scale set by logSNR; the expert target remains fixed. The fine model thus learns to correct variation produced by its own upstream generator.

\paragraph{Coverage of two fine noise positions.}
After bridging the selected proposal, we also construct a lower-noise continuation using the current fine model:
\begin{equation}
 X_b^{(K)}=\alpha_bU_K+\sigma_b\xi,\qquad
 X_{b'}^{(K)}=T^F_{b'\leftarrow b}(X_b^{(K)}).
 \label{eq:fine_states}
\end{equation}
We sample $\tau$ uniformly from $\{b,b'\}$ and regress the original demonstration from $X_\tau^{(K)}$. All proposal and fine-state construction is detached from gradient propagation, denoted $\sg[\cdot]$. The sampled loss estimates
\begin{equation}
 \mathcal L_F=\frac14\,\E\sum_{i=1}^2\sum_{t\in\{b,b'\}}
 \frac{\Frob{F_\psi(\sg[X_t^{(i)}],t,c)-A}^2}{Hd}.
 \label{eq:fine_loss}
\end{equation}
Each example samples one of four proposal--time pairs: $(U_1,b)$, $(U_1,b')$, $(U_2,b)$, or $(U_2,b')$, all supervised by the demonstration $A$. The expectation includes observations, expert actions, and Gaussian draws. Stop-gradient holds the constructed inputs fixed during differentiation; both denoisers are updated through their respective supervised losses.

\paragraph{What multiple proposals encourage.}
Fix the observation, demonstration, noise draws, and fine time. Write $y_i=F_\psi(\sg[X_\tau^{(i)}],\tau,c)$, $\bar y=(y_1+y_2)/2$, and $D=Hd$. Expanding the two squared errors gives the exact identity
\begin{equation}
 \frac{\sum_{i=1}^{2}\Frob{y_i-A}^2}{2D}
 =\frac{\Frob{\bar y-A}^2}{D}
 +\frac{\Frob{y_1-y_2}^2}{4D}.
 \label{eq:mixture_identity}
\end{equation}
The first term fits the common demonstration; the second penalizes disagreement between predictions from different proposals. Together with Eq.~\eqref{eq:proposal_kl}, this explains the training design: the coarse sampler produces structured input variation, and demonstration supervision couples the resulting outputs through a common target. The agreement term is already part of the squared loss, with its coefficient fixed by the identity. Section~\ref{sec:training_exps} separates proposal diversity from fine-time coverage while keeping deployment unchanged.

\paragraph{Combined objective.}
Let $\widehat Z_c=C_\theta(Z_{t_c},t_c,c)$ denote the supervised coefficient estimate. Equation~\eqref{eq:decomposition} gives a common action-space interpretation of its two losses:
\begin{align}
 \mathcal L_C&=\frac rH\mathcal L_Z+\mathcal L_{\mathrm{repr}}
 =\E\frac{\Frob{A-B\widehat Z_c}^2}{Hd},\nonumber\\
 \mathcal L&=\mathcal L_F+\mathcal L_C.
 \label{eq:total}
\end{align}
The factor $r/H=1/2$ expresses coefficient-wise MSE in full-action units. We jointly optimize the basis and both denoisers: $\mathcal L_C$ updates the coarse model and basis, while $\mathcal L_F$ updates the fine model through detached proposal inputs. The encoder stays frozen. Both reconstruction objectives have unit weight and use demonstration targets.

\subsection{Fixed Two-Evaluation Deployment}
\label{sec:deployment}
At inference, only the first proposal and the bridge-time fine prediction are needed:
\begin{align}
 U_1&=B_\phi(c)\Pi_C(C_\theta(\eta,t_a,c)),\nonumber\\
 \widehat A&=\Pi_F\!\left(F_\psi(\alpha_bU_1+\sigma_b\xi,b,c)\right).
 \label{eq:inference}
\end{align}
We compute the encoder and basis once, then generate, bridge, and refine the proposal using the same condition $c$, without another camera observation. We unnormalize $\widehat A$ and execute its three time-aligned actions. The additional proposal and lower-noise state are used only during training.

We use a 100-position cosine schedule~\cite{nichol2021improved} with $(t_a,t_a',b,b')=(75,50,25,0)$. Rank, noise positions, and uniform proposal/time sampling are shared settings across tasks. Position zero retains nonzero noise, and standard-normal initialization at $t_a$ supplies the sampler's approximate boundary condition. Appendices~\ref{app:training} and~\ref{app:sampling} give the clipping rules, schedule values, gradient paths, and complete training iteration.
\endgroup

%% file: sections/experiments.tex
\section{Experiments}
\label{sec:experiments}
\input{tables/main_results}
Across 53 simulated and four physical manipulation tasks, we evaluate success and inference cost. Controlled ablations and subspace-error measurements then examine the proposal, basis, bridge, and training diversity underlying the two-call design.

\subsection{Experimental Setup}
\paragraph{Tasks and training.}
We evaluate 50 Meta-World tasks~\cite{yu2020metaworld} and three Adroit tasks, Door, Hammer, and Pen~\cite{rajeswaran2018dexterous}. Each task has a policy and a 10-demonstration dataset. Policies receive two observation frames, each containing 512 XYZ points and a robot-state vector, predict four action steps, and execute three before replanning. \method initializes from a task-specific DP3 checkpoint pretrained on the 10 demonstrations. We freeze the encoder and normalizer and train the basis and two denoisers for 3,000 additional epochs using demonstration actions as targets. Eight demonstrations are used for this stage, with two held out. We use training batch size 128 and AdamW at $5\times10^{-5}$, and evaluate the final checkpoint. Appendix~\ref{app:sampling} gives the network and optimizer settings.

\paragraph{Baselines.}
We compare with ten-step DP3 and ForeDiffusion; one-step FlowPolicy, MP1, ManiFlow, ManiCM and Consistency Policy; and the autoregressive CARP and FreqPolicy. ForeDiffusion uses future-view conditioning, while CARP and FreqPolicy generate actions progressively. All methods use the common observation/action interface and evaluation protocol with their own training objectives. We adapt the observation encoders and action horizons of ManiFlow, FreqPolicy, ManiCM, CARP and Consistency Policy to the shared point-cloud setting. ManiCM uses a separately trained diffusion teacher, Consistency Policy an EDM teacher~\cite{karras2022edm}, and CARP a separately trained action tokenizer.

\paragraph{Evaluation.}
Each policy is evaluated over 200 episodes per task. Meta-World uses binary episode success; Adroit averages the goal-achieved indicators in each episode's final observation window. Overall averages the 53 task scores equally: $(50S_{\mathrm{MW}}+3S_{\mathrm{Adroit}})/53$. We report the mean and sample standard deviation across three training seeds for every method. The \method runs share DP3 seed-0 initialization, the data split, and rollout seed 0. Component ablations use the same fixed 18-task panel and three training seeds; sensitivity comparisons use a fixed 15-task panel under the same evaluation budget. Both panels were selected using earlier results to study component and parameter differences. Appendix~\ref{app:simulation} lists the tasks in each panel.

\paragraph{Inference cost.}
At batch size one on an NVIDIA RTX~4090, we report denoiser NFE and policy-forward latency. The timed \method pass includes observation normalization, encoding, basis prediction, both denoiser calls, bridging, and action unnormalization: two calls in $3.77$\,ms. All methods use the same tasks, observation inputs, and rollout protocol.

\subsection{Quality and Efficiency}
\performancefigure
\method achieves the highest overall mean in Table~\ref{tab:main}: $77.42\%$, with gains of $3.23$ and $2.06$ points over DP3 and ForeDiffusion using two denoiser calls instead of ten. It also improves on one-step FlowPolicy, MP1, and Consistency Policy by $3.71$, $1.14$, and $2.89$ points. Consistency Policy has the highest Adroit mean ($68.14\%$); \method scores $78.08\%$ on Meta-World and $66.44\%$ on Adroit.

At $3.77$\,ms, \method is $10.68\times$ faster than DP3 and $10.83\times$ faster than ForeDiffusion (Figure~\ref{fig:performance}). It improves the mean score over MP1 by $1.14$ points with $0.94$\,ms additional latency, combining explicit full-space correction with near-one-step speed.

On the 13 Hard and Very Hard Meta-World tasks in Table~\ref{tab:main}, \method scores $38.97\pm1.29\%$, compared with $37.71\pm1.41\%$ for MP1 and $35.27\pm1.48\%$ for DP3. Appendix~\ref{sec:complete_results} reports the difficulty-group, per-seed, and task-wise results.

\subsection{Does the Fine Model Benefit from a Proposal?}
\label{sec:proposal_exps}
\input{tables/proposal_bridge_results}
We retrain with fine input $\sigma_b\xi$ instead of $\alpha_bU+\sigma_b\xi$, removing the proposal mean in both training and inference. Observation conditioning, auxiliary coarse/basis training, fine-time coverage, initialization, and duration remain matched. Deployment requires only the fine call, isolating the proposal's information.

The proposal improves the fixed 18-task score by $1.72$ points (Table~\ref{tab:proposal_bridge}), providing action structure beyond observation conditioning for the fine model to correct.

\subsection{Observation-Conditioned Action Representation}
\label{sec:structure_exps}
\input{tables/structure_plan}
We compare the learned rank-two basis with a fixed constant/trend basis and a full-rank coarse model. Fixed rank two tests observation-dependent orientation at the same dimension. Full rank uses $B=I_4$, coefficient weight $r/H=1$, and zero omitted-subspace loss; it tests the compact representation while retaining two-stage generation.

The learned basis improves on fixed rank two by $1.85$ points and full rank by $1.22$ points, while predicting half as many coarse coefficients as full rank (Table~\ref{tab:structure}). This follows Eq.~\eqref{eq:decomposition}: the compact basis organizes the proposal, while the full-space fine stage recovers the complete action.

\subsection{Stochastic Bridging}
\label{sec:bridge_exps}
We retrain with $X_b=\alpha_bU$, removing bridge noise in training and inference while retaining the stochastic proposal, conditioning, and two calls. Bridge noise improves the fixed 18-task score by $1.10$ points (Table~\ref{tab:proposal_bridge}) at the same inference cost. In Eq.~\eqref{eq:bridge_split}, it supplies variation within and outside the proposal subspace for full-space correction.

\subsection{Training Diversity at Fixed Inference Cost}
\label{sec:training_exps}
\trainingdiversityfigure
We vary two training settings: whether to include $U_2$ proposals and whether to supervise the lower-noise position $b'$. All four variants are trained with three seeds on the same fixed 18 tasks and deploy $U_1$ at position $b$ with exactly $1+1$ calls.

In Figure~\ref{fig:training_diversity}, removing the lower-noise position, second proposal, or both reduces success by $2.06$, $1.94$, and $1.51$ points. Proposal mixing varies the upstream estimate; fine-time coverage supplies another correction state. Their common demonstration target ties the inputs together through Eq.~\eqref{eq:mixture_identity}, improving the same two-call policy.

\subsection{What Does the Fine Stage Correct?}
\label{sec:mechanism_exps}
\subspacecorrectionfigure
\robottasksfigure
We measure the two terms of Eq.~\eqref{eq:decomposition} on the 18-task audit panel. Before refinement, projected error is $\|P(A-U_1)\|_F^2/(Hd)$ and complementary error is $\|QA\|_F^2/(Hd)$. After refinement, they are $\|P(A-\widehat A)\|_F^2/(Hd)$ and $\|Q(A-\widehat A)\|_F^2/(Hd)$. This follows the same basis and audit windows through both stages.

Figure~\ref{fig:subspace_correction} shows lower projected error on all 18 tasks and lower complementary error on 17; total full-chunk error decreases on all 18. The second call corrects both terms in Eq.~\eqref{eq:decomposition}: coefficient error within the proposal subspace and action content omitted by the coarse stage.

\subsection{Bridge and Training-State Sensitivity}
\label{sec:sensitivity_exps}
We vary the bridge position $b$ and the training probability $p=\Pr(\tau=b')$ of the lower-noise fine state. Bridge comparisons use $b\in\{15,25,35\}$ with $p=1/2$; training-state comparisons use $p\in\{1/4,1/2,3/4\}$ at $b=25$. All retain uniform proposal selection, rank, data split, and fixed $1+1$ deployment, with matched retraining. Changing $b$ adjusts the scale of proposal error in Eq.~\eqref{eq:bridge_kl}; changing $p$ adjusts the frequency of lower-noise supervision in Eq.~\eqref{eq:fine_loss}.
\input{tables/sensitivity_results}
The default $b=25$, $p=1/2$ gives $59.74\pm0.55\%$ on the fixed 15 tasks (Table~\ref{tab:sensitivity}). Moving the bridge to 15 or 35 gives $58.28\%$ and $58.41\%$; changing $p$ to $1/4$ or $3/4$ gives $58.40\%$ and $57.95\%$. The default has the highest mean, with two-call inference throughout.

\subsection{Real-World Manipulation}
\label{sec:real_robot}
\robotsetupfigure
\input{tables/real_robot_results}
\paragraph{Platform and tasks.}
We compare \method with ten-step DP3 and one-step MP1 on four tasks using a six-DoF PiPER, parallel gripper, and fixed RealSense D435 (Figures~\ref{fig:piper_tasks} and~\ref{fig:piper_setup}). One author collected all demonstrations through leader--follower teleoperation and conducted all physical trials; no external participants were recruited. The experiments evaluate robot task completion. Each tray task has 50 demonstrations and the drawer task has 20, varying five object colors, starting positions, and orientations.

\paragraph{Observations and training.}
The point-cloud interface uses 512 XYZ points from the fixed camera and seven-dimensional joint and gripper states and actions. Wrist and side recordings are used for visualization. At 20\,Hz, the policies receive two frames, predict four actions, and execute three before replanning. DP3 trains for 3,000 epochs; \method initializes from it and trains for 3,000 more with batch size 128 and multi-proposal supervision. Appendix~\ref{sec:real_robot_details} gives the preprocessing and episode splits.

\paragraph{Task completion and inference cost.}
Success requires object release in the tray, or placement and drawer closing, without intervention. Over 20 trials per method and task (Table~\ref{tab:real_robot}), \method achieves $92.50\%$ success versus $76.25\%$ for MP1 and $70.00\%$ for DP3, improving over MP1 by 15--20 points on every task. The gain over MP1 widens from $1.14$ points in simulation to $16.25$ on physical tasks. Mean task-level forward P50 is $6.28$ versus $5.35$\,ms: $0.93$\,ms additional latency, while retaining a $6.6\times$ speedup over DP3. Together with the controlled ablations, this demonstrates the value of compact proposal generation followed by full-space correction for low-latency physical manipulation.

%% file: tables/main_results.tex
\begin{table*}[t]
\centering
\small
\caption{\textbf{Manipulation performance and inference cost on 53 tasks.} Scores are mean $\pm$ sample standard deviation across three training seeds, with equal task weights. Hard+VH denotes the 13 Hard and Very Hard Meta-World tasks. Latency uses an RTX~4090 at batch size one. A dash denotes a non-comparable NFE count.}
\label{tab:main}
\begin{tabular}{lccccc r}
\toprule
Method & NFE & Meta-World (50) & Hard+VH (13) & Adroit (3) & Overall (53) & Time (ms)\\
\midrule
DP3~\cite{ze2024dp3} & 10 & $75.04\pm1.12$ & $35.27\pm1.48$ & $60.06\pm1.51$ & $74.19\pm1.14$ & 40.26\\
FlowPolicy~\cite{zhang2025flowpolicy} & 1 & $74.62\pm1.06$ & $36.92\pm1.42$ & $58.56\pm1.17$ & $73.71\pm1.06$ & 4.51\\
MP1~\cite{sheng2026mp1} & 1 & $77.18\pm0.87$ & $37.71\pm1.41$ & $61.28\pm0.59$ & $76.28\pm0.80$ & 2.83\\
ForeDiffusion~\cite{xie2026forediffusion} & 10 & $75.89\pm0.94$ & $31.53\pm2.46$ & $66.39\pm1.83$ & $75.36\pm0.86$ & 40.83\\
ManiFlow~\cite{yan2025maniflow} & 1 & $70.81\pm0.10$ & $29.77\pm0.71$ & $59.58\pm3.76$ & $70.17\pm0.16$ & $4.88$\\
FreqPolicy~\cite{zhong2025freqpolicy} & -- & $73.13\pm0.60$ & $32.04\pm2.43$ & $30.22\pm5.21$ & $70.70\pm0.49$ & $35.73$\\
ManiCM~\cite{lu2024manicm} & 1 & $67.65\pm0.32$ & $29.06\pm1.24$ & $65.08\pm0.90$ & $67.51\pm0.34$ & $4.60$\\
CARP~\cite{gong2025carp} & -- & $51.90\pm0.54$ & $12.67\pm0.95$ & $14.64\pm3.57$ & $49.79\pm0.71$ & $11.10$\\
Consistency Policy~\cite{prasad2024consistency} & 1 & $74.91\pm0.26$ & $34.82\pm0.52$ & $\mathbf{68.14\pm2.33}$ & $74.53\pm0.35$ & $4.70$\\
\midrule
\method (ours) & 2 & $\mathbf{78.08\pm0.42}$ & $\mathbf{38.97\pm1.29}$ & $66.44\pm1.21$ & $\mathbf{77.42\pm0.38}$ & $3.77$\\
\bottomrule
\end{tabular}
\end{table*}

%% file: tables/proposal_bridge_results.tex
\begin{table}[t]
\centering
\small
\caption{\textbf{Proposal and bridge interventions.} Fixed 18 tasks, three training seeds, and 200 episodes per task and seed. Scores are mean $\pm$ sample standard deviation.}
\label{tab:proposal_bridge}
\begin{tabular}{lrr}
\toprule
Variant & NFE & Score (\%)\\
\midrule
Full & 2 & $59.08\pm0.99$\\
No proposal input & 1 & $57.37\pm0.51$\\
No bridge noise & 2 & $57.99\pm0.13$\\
\bottomrule
\end{tabular}
\end{table}

%% file: tables/structure_plan.tex
\begin{table}[!ht]
\centering
\small
\caption{\textbf{Action representation at fixed $1+1$ inference.} Mean $\pm$ sample standard deviation over three training seeds on the fixed 18-task panel, with 200 episodes per task and seed.}
\label{tab:structure}
\begin{tabular}{lr}
\toprule
Coarse representation & Score (\%)\\
\midrule
Adaptive rank two & $\mathbf{59.08\pm0.99}$\\
Fixed rank two & $57.23\pm0.37$\\
Full rank & $57.87\pm0.82$\\
\bottomrule
\end{tabular}
\end{table}

%% file: tables/sensitivity_results.tex
\begin{table}[!ht]
\centering
\small
\caption{\textbf{Bridge and training-state sensitivity.} Matched retraining on the fixed 15-task panel; three training seeds and 200 episodes per task and seed. All settings retain fixed $1+1$ deployment.}
\label{tab:sensitivity}
\begin{tabular}{ccr}
\toprule
Bridge position $b$ & Fine-state probability $p$ & Score (\%)\\
\midrule
15 & $1/2$ & $58.28\pm0.67$\\
25 & $1/2$ & $\mathbf{59.74\pm0.55}$\\
35 & $1/2$ & $58.41\pm1.22$\\
25 & $1/4$ & $58.40\pm0.43$\\
25 & $3/4$ & $57.95\pm0.40$\\
\bottomrule
\end{tabular}
\end{table}

%% file: tables/real_robot_results.tex
\begin{table}[tb]
\centering
\small
\setlength{\tabcolsep}{2.2pt}
\caption{\textbf{Real-world manipulation on PiPER.} Success over 20 trials per task and forward-pass P50 in milliseconds. Mean averages the four task-level values; Drawer requires placement and closing.}
\label{tab:real_robot}
\begin{tabular}{@{}lccccc@{}}
\toprule
Method & Cube & Cylinder & Cuboid & Drawer & Mean\\
\midrule
\multicolumn{6}{l}{Success (\%)}\\
DP3 & 70 & 80 & 60 & 70 & 70.00\\
MP1 & 75 & 80 & 70 & 80 & 76.25\\
\method & \textbf{90} & \textbf{100} & \textbf{85} & \textbf{95} & \textbf{92.50}\\
\midrule
\multicolumn{6}{l}{Forward P50 (ms)}\\
DP3 & 41.64 & 40.50 & 42.19 & 41.37 & 41.43\\
MP1 & \textbf{4.71} & \textbf{5.39} & \textbf{6.08} & 5.21 & \textbf{5.35}\\
\method & 5.87 & 6.93 & 7.33 & \textbf{4.98} & 6.28\\
\bottomrule
\end{tabular}
\end{table}

%% file: sections/conclusion.tex
\section{Conclusion}
We presented \method, a two-step point-cloud policy combining observation-conditioned orthogonal proposals, a logSNR-parameterized Gaussian bridge, and full-space correction. Multi-proposal demonstration supervision enriches training while preserving fixed $1+1$ inference. Complementary generation and correction reconcile low inference cost with accurate task completion.

\paragraph{Limitations.}
Our real-world evaluation covers four PiPER tasks; limited experimental resources prevented testing on more complex manipulation scenarios. Robustness to changes in camera mounting remains untested. The method also depends on task-specific DP3 pretraining, adding a training stage before optimization of our two-stage policy. For the real-world experiments, the reported forward-pass latency excludes camera capture and network transport; it does not measure the full robot control cycle.

%% file: sections/llm_usage.tex
\section*{LLM Usage Statement}
We used OpenAI ChatGPT to assist with English-language polishing of the manuscript, including word choice, grammar, and clarity, and with literature searches to identify potentially relevant prior work. The authors are responsible for verifying the accuracy and relevance of all cited references and retain full responsibility for the scientific content, conclusions, and final manuscript.

%% file: sections/derivations.tex
\section*{Appendix: Mathematical Derivations}
We use the notation of Sec.~\ref{sec:method}: $A\in\R^{H\times d}$ contains $H=4$ successive actions, $c=E(o)$ is the observation condition, and $D=Hd$ is the number of scalar action entries. A temporal basis acts on the rows of $A$; the diffusion index $t$ specifies a noise level for the entire chunk.

\section{From a temporal basis to a coarse training loss}
\label{app:basis}
\paragraph{Constructing the two columns.}
Each action coordinate has a level shared across time and a deviation from that level. The unit vector for the first component is $b_0=\mathbf{1}/2$. To parameterize the second, take the three columns of
\begin{equation}
 C=\begin{bmatrix}
 -3/\sqrt{20} &  1/2 & -1/\sqrt{20}\\
 -1/\sqrt{20} & -1/2 &  3/\sqrt{20}\\
  1/\sqrt{20} & -1/2 & -3/\sqrt{20}\\
  3/\sqrt{20} &  1/2 &  1/\sqrt{20}
 \end{bmatrix}.
\end{equation}
Each column sums to zero, each has unit norm, and their pairwise inner products vanish. They therefore span the three-dimensional zero-mean subspace of $\R^4$. Write $q=(v_\phi(c)+e_1)/\norm{v_\phi(c)+e_1}_2$ and $b_1=Cq$. The offset $e_1=(1,0,0)^\top$ selects the first column of $C$ when the predictor is initialized at zero: initially $b_1$ is a linear trend. For a norm at or below $10^{-8}$ we use $q=e_1$. In all cases the learned direction has unit length, and
\begin{equation}
 b_0^\top b_1=\tfrac12\mathbf{1}^\top Cq=0,\qquad
 b_1^\top b_1=q^\top C^\top Cq=1,\qquad
 B^\top B=\begin{bmatrix}b_0^\top b_0&b_0^\top b_1\\b_1^\top b_0&b_1^\top b_1\end{bmatrix}=I_2 .
\end{equation}
Thus Eq.~\eqref{eq:basis} lets the observation rotate the second direction within the zero-mean subspace while preserving the constant direction.

\paragraph{Encoding, decoding, and the part left to refine.}
For one action coordinate $a\in\R^4$, $B^\top a=(b_0^\top a,b_1^\top a)^\top$ gives two scalar coordinates. Decoding gives $BB^\top a=b_0(b_0^\top a)+b_1(b_1^\top a)$. Applied columnwise this yields $Z^*=B^\top A$ and $BZ^*=PA$, where $P=BB^\top$. Since $P^\top=P$ and $P^2=B(B^\top B)B^\top=P$, $P$ is the orthogonal projector onto the columns of $B$~\cite{boyd2018vmls,golub2013matrix}. Set $Q=I_H-P$. Then $A=PA+QA$ and $B^\top QA=(B^\top-B^\top BB^\top)A=0$.

For a proposal $U=B\widehat Z$, subtract $U$ from this decomposition. The two summands are perpendicular in the Frobenius inner product, and $B$ preserves coefficient norms:
\begin{align}
 A-U &= B(Z^*-\widehat Z)+QA, &
 \langle B(Z^*-\widehat Z),QA\rangle_F &= \operatorname{tr}((Z^*-\widehat Z)^\top B^\top QA)=0,\\
 \Frob{BM}^2&=\operatorname{tr}(M^\top B^\top BM)=\Frob{M}^2
 \qquad (M\in\R^{r\times d}).\nonumber
\end{align}
Expanding the square now gives the normalization used in Eqs.~\eqref{eq:decomposition} and~\eqref{eq:total}:
\begin{equation}
 \frac{\Frob{A-U}^2}{Hd}
 =\underbrace{\frac{r}{H}\frac{\Frob{Z^*-\widehat Z}^2}{rd}}_{\text{coefficient prediction}}
 +\underbrace{\frac{\Frob{QA}^2}{Hd}}_{\text{demonstration outside the chosen basis}} .
\end{equation}
Here $r/H=1/2$ converts an average over coefficient entries into an average over action entries. For a fixed basis the best coarse reconstruction is $PA$; allowing the fine prediction to use all $H$ rows lets it correct both terms.

\clearpage
\section{What the Gaussian bridge passes to the fine stage}
\label{app:bridge}
\paragraph{Signal and noise in the two subspaces.}
At the bridge position $b$, Eq.~\eqref{eq:bridge} gives $X_b=\alpha_bU+\sigma_b\xi$, with independent standard Gaussian entries in $\xi\in\R^{H\times d}$. Because $PB=B$ and $QB=0$,
\begin{equation}
 PX_b=\alpha_bU+\sigma_bP\xi,\qquad QX_b=\sigma_bQ\xi .
\end{equation}
For any one column $\xi_j$, the cross-covariance of $P\xi_j$ and $Q\xi_j$ is $PI_HQ^\top=0$. These jointly Gaussian projections are independent conditional on the basis. Proposal sampling thus changes the signal in $P$, while the same bridge draw introduces noise in both subspaces. The fine denoiser uses $c$ and the entire $X_b$ to predict the full action.

\paragraph{Distance to the demonstration-centered input.}
Fix $A$ and $U$. Stack their columns into vectors $a,u\in\R^D$, so that $\norm{u-a}_2^2=\Frob{U-A}^2$. Let $p=q_b(\cdot\mid U)$ and $q=q_b(\cdot\mid A)$. Their covariance is the same, $\sigma_b^2I_D$. The normalizing constants in their Gaussian densities therefore cancel~\cite{cover2006information}. Write $\Delta=\alpha_b(u-a)$ and take $x=\alpha_b u+\sigma_b\epsilon$ under $p$, with $\epsilon\sim\Normal(0,I_D)$. Then
\begin{align}
 \log\frac{p(x)}{q(x)}
 &=\frac{\norm{x-\alpha_ba}_2^2-\norm{x-\alpha_bu}_2^2}{2\sigma_b^2}
 =\frac{\norm{\Delta}_2^2+2\sigma_b\epsilon^\top\Delta}{2\sigma_b^2},\\
 \KL(p\|q)
 &=\E_p\!\left[\log\frac{p(x)}{q(x)}\right]
 =\frac{\alpha_b^2}{2\sigma_b^2}\Frob{U-A}^2
 =\frac{e^{\lambda_b}}{2}
   \left(\Frob{\widehat Z-Z^*}^2+\Frob{QA}^2\right).
\end{align}
The cross term vanishes because $\E[\epsilon]=0$. The last step substitutes the reconstruction identity and $\lambda_b=\log(\alpha_b^2/\sigma_b^2)$ from Eq.~\eqref{eq:noise}. This gives Eq.~\eqref{eq:bridge_kl}: the schedule determines how strongly a given proposal error shifts the distribution seen by the fine denoiser.

\paragraph{Distance between the two training proposals.}
Condition now on $U_1$ and $U_2$ from the same observation. Both lie in the same basis, so $U_1-U_2=B(\widehat Z_1-\widehat Z_2)$. Applying the preceding calculation with means $\alpha_bU_1$ and $\alpha_bU_2$ gives
\begin{equation}
 \KL\!\left(q_b(\cdot\mid U_1)\,\|\,q_b(\cdot\mid U_2)\right)
 =\tfrac12 e^{\lambda_b}\Frob{U_1-U_2}^2
 =\tfrac12 e^{\lambda_b}\Frob{\widehat Z_1-\widehat Z_2}^2 .
\end{equation}
Unlike the comparison with $A$, the common omitted subspace contributes no mean difference here. Across sampled proposals at fixed $c$, write $\Sigma_U=\operatorname{Cov}(\operatorname{vec}U\mid c)$. Independence of the bridge noise gives
\begin{equation}
 \operatorname{Cov}(\operatorname{vec}X_b\mid c)
   =\alpha_b^2\Sigma_U+\sigma_b^2 I_D .
\end{equation}
The first term measures variation supplied by the coarse generator; the second comes from the prescribed diffusion position. For the cosine schedule used in the main text~\cite{nichol2021improved}, the four $(\alpha_t,\sigma_t)$ pairs at $t=75,50,25,0$ are respectively $(0.365369,0.930863)$, $(0.691567,0.722313)$, $(0.914123,0.405437)$, and $(0.999684,0.025125)$. Thus $b=25$ fixes both the proposal scale and the bridge variance, and $b'=0$ is a distinct, lower-noise input.

\clearpage
\section{From four training inputs to one deployed path}
\label{app:training}
\paragraph{Constructing a second proposal from the first draw.}
For a denoiser's raw clean estimate $\widehat x=G(x_t,t,c)$, solving $x_t=\alpha_t\widehat x+\sigma_t\widehat\epsilon$ gives $\widehat\epsilon=(x_t-\alpha_t\widehat x)/\sigma_t$. A deterministic continuation~\cite{song2021ddim} reuses this direction at $s$, with the clipped clean estimate in its mean term:
\begin{equation}
 T^G_{s\leftarrow t}(x_t)=\alpha_s\Pi_G(\widehat x)+\sigma_s\widehat\epsilon .
\end{equation}
The coefficient clip follows directly from the normalized action bound $|A_{hj}|\leq 1$:
\begin{equation}
 |(B^\top A)_{kj}|=\left|\sum_{h=1}^H B_{hk} A_{hj}\right|
 \leq \sum_{h=1}^H |B_{hk}|\,|A_{hj}|
 \leq \sum_{h=1}^H |B_{hk}| .
\end{equation}
Hence $\Pi_C$ clips each coefficient row to the symmetric interval given by that column sum; $\Pi_F$ clips action entries to $[-1,1]$. The regression losses use the raw predictions.

From a common draw $\eta\sim\Normal(0,I_{rd})$, the coarse prediction at $t_a=75$ decodes to $U_1$. Applying $T^C_{50\leftarrow75}$ to $\eta$ and evaluating the same coarse denoiser at $50$ yields $U_2$ as in Eq.~\eqref{eq:proposals}. For either proposal, bridge noise produces $X_b^{(i)}$ and $T^F_{b'\leftarrow b}$ produces $X_{b'}^{(i)}$. All four paths share the same expert action $A$.

\paragraph{Why sampling one case trains the four-case average.}
Write $y_{it}=F_\psi(\sg[X_t^{(i)}],t,c)$ and $\ell_{it}=\Frob{y_{it}-A}^2/D$. For fixed demonstration and coupled noise draws, choose $K$ uniformly from $\{1,2\}$ and independently choose $\tau$ uniformly from $\{b,b'\}$. Each pair has probability $1/4$, so
\begin{equation}
 \E_{K,\tau}[\ell_{K\tau}]
 =\tfrac14(\ell_{1b}+\ell_{1b'}+\ell_{2b}+\ell_{2b'}) .
\end{equation}
Averaging over demonstrations and Gaussian draws gives Eq.~\eqref{eq:fine_loss}. Each example contributes one supervised fine prediction. The proposal and continuation inputs are detached for this update; the next batch constructs new inputs using the current generators.

\paragraph{What a common target couples.}
At a fixed fine time $t$, write $y_i=y_{it}$, $\bar y=(y_1+y_2)/2$, and $\delta=(y_1-y_2)/2$. The two prediction errors are $(\bar y-A)+\delta$ and $(\bar y-A)-\delta$. Their squared norms have opposite cross terms, giving
\begin{align}
 \frac{\Frob{y_1-A}^2+\Frob{y_2-A}^2}{2D}
 &=\frac{2\Frob{\bar y-A}^2+2\Frob{\delta}^2}{2D}
 =\frac{\Frob{\bar y-A}^2}{D}+\frac{\Frob{y_1-y_2}^2}{4D}.
\end{align}
Thus fitting the demonstration also penalizes disagreement between the two predictions, with the factor $1/4$ fixed by the expansion. The coefficient and representation losses update the coarse denoiser and basis; the fine loss updates the full-action denoiser. Both stages use the same frozen observation encoder.

\paragraph{Deployment.}
Inference follows the $(U_1,b)$ path. The coarse call supplies $U_1=B\Pi_C(C_\theta(\eta,75,c))$; the fine call returns $\widehat A=\Pi_F(F_\psi(\alpha_bU_1+\sigma_b\xi,b,c))$. After unnormalization, the controller executes the three rows aligned to the latest observation and replans. The second proposal and the lower-noise continuation diversify training inputs while leaving this two-call path unchanged.

%% file: sections/simulation_protocol.tex
\section{Sampling and training details}
\label{app:sampling}
\paragraph{Observations and networks.}
Each observation contains 512 workspace-cropped XYZ points sampled by farthest-point sampling. Meta-World uses a nine-dimensional state containing the Cartesian positions of the end effector and the two fingertips; Adroit uses 24 hand-joint coordinates. We use the affine observation and action normalizers stored in the DP3 checkpoint. The point encoder produces 64 features per frame, which are combined with the robot-state features. Features from two consecutive frames form the global condition for both denoisers.

Both denoisers use a temporal U-Net with FiLM conditioning, a 128-dimensional diffusion-time embedding, kernel size 5, and eight groups in GroupNorm. The coarse network has stage widths $(512,1024)$ and processes two coefficient rows; the fine network has widths $(512,1024,2048)$ and processes four action rows. The fine network is initialized from DP3, and matching parameter tensors are copied into the coarse network. The basis predictor uses one hidden layer of width 64 with SiLU activation and a zero-initialized output layer.

\paragraph{Noise schedule.}
We use a cosine schedule~\cite{nichol2021improved} with 100 noise positions:
\begin{center}
\begin{tabular}{rrrr}
\toprule
$t$&$\alpha_t$&$\sigma_t$&$\lambda_t$\\\midrule
75&0.365369&0.930863&$-1.870406$\\
50&0.691567&0.722313&$-0.086997$\\
25&0.914123&0.405437&$1.625997$\\
0&0.999684&0.025125&$7.367141$\\
\bottomrule
\end{tabular}
\end{center}
The sampler starts from a standard-normal coarse latent at position 75 in both training and inference. This approximates the noise boundary at a finite schedule position. We vary the bridge position in the sensitivity study.

\paragraph{Hyperparameters.}
We use $H=4$, $r=2$, the four noise positions above, uniform proposal/time sampling, and unit weights for the fine and coarse objectives across tasks. The coefficient weight $r/H$ follows from dimensional normalization.

\paragraph{One training iteration.}
For each demonstration chunk, compute $c$, $B$, $Z^*=B^\top A$, and $QA$. Sample a coarse time from $75,50$, corrupt $Z^*$, and compute coefficient-denoising MSE. Under stop-gradient, draw a fresh coarse latent, produce $U_1,U_2$, and sample one proposal with probability $1/2$. Bridge it at position 25, construct its position-0 continuation with the fine network, and select a fine time from $25,0$. Supervise the prediction from this detached input with $A$. Sum the fine MSE, half the coefficient MSE, and the omitted-action MSE over the full normalized chunk. Update the basis and both denoisers while keeping the encoder frozen.

Each training batch makes three coarse forwards (one supervised and two detached proposal calls) and two fine forwards (one detached continuation and one supervised prediction). These five training forwards become two denoiser evaluations at deployment.

The fine loss updates the fine denoiser. The coefficient loss updates the coarse denoiser and basis, including the basis dependence of the corrupted coefficients and their target. The representation loss updates the basis. All action targets are demonstrations.

\paragraph{Optimization.}
We use AdamW with training batch size 128, initial learning rate $5\times10^{-5}$, $\beta_1=0.95$, $\beta_2=0.999$, $\epsilon=10^{-8}$, and weight decay $10^{-6}$. The learning rate follows cosine decay after 500 warm-up updates. Each batch produces one optimizer update, with the global gradient norm clipped to 1. We train in FP32 and evaluate the final, non-EMA parameters after 3,000 epochs. The generator-training seeds are 0, 1, and 2, with demonstration split seed 0.

\paragraph{Training stages.}
Training consists of task-specific DP3 pretraining followed by 3,000 epochs of basis/coarse/fine optimization. All three policy-training seeds use the same DP3 initializer.

\section{Simulation protocol and diagnostic panels}
\label{app:simulation}
\paragraph{Scoring.}
Each policy runs 200 episodes per task. Meta-World counts an episode as successful if the environment's success flag is reached during the rollout. Adroit averages the goal-achievement flags in the final two-step information history, then averages across episodes. We first average task scores within each training seed and then compute the mean and sample standard deviation across seeds.

The 53-task average weights each task equally. Policy-training seeds 0, 1, and 2 score $77.424528\%$, $77.033019\%$, and $77.797170\%$, respectively, giving a mean of $77.418239\%$ and sample standard deviation of $0.382114$ percentage points. All use the same DP3 initialization, episode split, and rollout seed.

All seven component controls are retrained on the same fixed 18 tasks with training seeds 0, 1, and 2 and 200 evaluation episodes per task and seed. The complete-model reference reuses the corresponding mainline runs, with the same training seeds. Its three panel means are $59.083333\%$, $58.097222\%$, and $60.069444\%$, giving $59.083333\pm0.986111\%$.

An additional seed-0 representation comparison covers all 53 tasks: full rank scores $77.372642\%$, compared with $77.424528\%$ for adaptive rank two. Their Meta-World scores are $77.78\%$ and $78.00\%$, and their Adroit scores are $70.583333\%$ and $67.833333\%$, respectively. Full rank wins on 12 tasks, ties on 28, and loses on 13.

\paragraph{Diagnostic task panels.}
The fixed 18-task component panel contains Adroit Door and Pen, and Meta-World Bin Picking, Box Close, Coffee Push, Hand Insert, Handle Pull, Handle Pull Side, Lever Pull, Peg Insert Side, Peg Unplug Side, Pick Out of Hole, Push Back, Reach Wall, Shelf Place, Stick Pull, Dial Turn, and Push. Every component control uses this same set.

The fixed 15-task sensitivity panel contains Adroit Door and Pen, and Meta-World Bin Picking, Coffee Push, Hand Insert, Handle Pull, Handle Pull Side, Lever Pull, Peg Insert Side, Pick Out of Hole, Reach Wall, Shelf Place, Pick Place Wall, Box Close, and Dial Turn. All five settings use this same set and three training seeds. The default setting shares the corresponding full-model runs.

The separate mechanism-audit panel uses training seed 1. It contains Adroit Door, Hammer, and Pen, and Meta-World Bin Picking, Button Press, Coffee Push, Hand Insert, Handle Pull, Handle Pull Side, Lever Pull, Peg Insert Side, Pick Out of Hole, Reach Wall, Shelf Place, Box Close, Peg Unplug Side, Push Back, and Stick Pull.

\paragraph{Training interventions.}
The four cells independently retain or remove $U_2$ proposals and position-$b'$ fine supervision. Their three-seed means on the fixed 18-task panel are $59.083333\%$ (both retained), $57.148148\%$ ($U_1$ only), $57.018519\%$ (position $b$ only), and $57.569444\%$ (both removed). Each control retains the common initialization, duration, auxiliary coarse supervision, and random-draw layout.

In the proposal-input control, fine inputs use zero proposal mean at training and deployment, but auxiliary coarse/basis supervision remains active. Its three-seed mean on the fixed 18 tasks is $57.365741\%$, compared with $59.083333\%$ for the full policy. This is a retrained input intervention with one fine call at deployment.

The default sensitivity setting $(b,p)=(25,1/2)$ scores $59.744444\pm0.551345\%$. Bridge positions 15 and 35 at $p=1/2$ score $58.277778\pm0.674400\%$ and $58.411111\pm1.215791\%$. At $b=25$, probabilities $1/4$ and $3/4$ score $58.400000\pm0.431084\%$ and $57.950000\pm0.404145\%$. Each standard deviation is computed across the three task-averaged training-seed scores.

\paragraph{Paired error measurements.}
We compare the coarse proposal and fine prediction for each observation using the same basis and demonstration. Each task contributes 100 or 200 action windows from its held-out episode. Errors are normalized by $Hd$ and averaged first within tasks, then across the 18 tasks. Coarse projected and complementary MSEs are $0.0381336653$ and $0.0054297348$; after the fine call they are $0.0041057760$ and $0.0006172949$. The largest task-mean numerical residual in the Pythagorean identity is $1.37\times10^{-8}$.

\paragraph{Inference latency.}\label{app:sim_latency}
We measure the wall-clock duration of the policy forward call at inference batch size one on an NVIDIA RTX~4090. Inputs are observation tensors on the GPU, and the call returns action tensors on the GPU. It covers normalization, point-cloud and robot-state encoding, basis prediction, coarse generation, Gaussian bridging, fine prediction, and action unnormalization. We average forward-call durations within each episode and then over episodes. The fixed $1+1$ policy takes $3.77$\,ms.

%% file: sections/supplement_real_robot.tex
\section{Real-Robot Data and Training}
\label{sec:real_robot_details}
The four task datasets contain 170 accepted teleoperated demonstrations in total: 50 each for cube, cylinder, and cuboid placement into a tray, and 20 for cube placement into a drawer followed by closing. Each task includes five object colors and varied starting positions and orientations. Splits are made at the episode level before constructing overlapping observation--action windows. Each tray task uses 40 training, five validation, and five test demonstrations; the drawer task uses 16, two, and two. Validation action error selects the deployment checkpoint independently for each method and task.

\paragraph{Data collection.}
One author collected all demonstrations by leader--follower teleoperation, reset the scenes, and ran the autonomous trials. No external participants were recruited.

\paragraph{Depth observations.}
The D435 records RGB and depth at $640\times480$ resolution and 30\,Hz. For a depth pixel $(u,v)$ with metric depth $z$, its camera-frame coordinates are $((u-c_x)z/f_x,(v-c_y)z/f_y,z)$, where $(f_x,f_y,c_x,c_y)$ are the depth intrinsics. We retain depths between 0.15 and 1.5\,m and use a task workspace crop: $[130,240,560,480]$ for the tray tasks and $[80,160,560,480]$ for the drawer task, expressed as left/top/right/bottom pixel boundaries. Up to 4,096 valid candidates are sampled deterministically, followed by farthest-point sampling to 512 points. XYZ remains in the optical coordinates of the fixed depth camera, whose mounting is unchanged between data collection and deployment. The fixed-camera XYZ points form the visual input; wrist and side RGB recordings provide additional views of the rollouts.

\paragraph{State and action alignment.}
Examples are sampled at 20\,Hz. For each observation time, we use the most recent available camera, robot-feedback, and command-target records, with maximum ages of 75, 30, and 100\,ms, respectively. Robot feedback provides state, while the recorded leader-to-follower target commands provide action supervision. Joint order is J1--J6, with protocol values converted from $0.001^\circ$ to radians. Gripper targets and feedback are decoded in the V3 opening mode and converted from $0.001$\,mm to meters. The seven-dimensional action is therefore six joint targets followed by gripper opening. Normalization uses only the training split. The same task-specific preprocessing and normalizers are used in training and inference.

\paragraph{Optimization.}
DP3 is trained for 3,000 epochs on each task; \method then trains for another 3,000 epochs from that task's DP3 checkpoint. The observation encoder and normalizer are fixed during this second stage. Both use batch size 128; the policy architecture and losses retain the simulation setting, with seven-dimensional states and actions. A four-action chunk is predicted from two observation frames, and actions at indices 1--3 are executed before replanning. Fixed $1+1$ inference is used for \method and ten denoiser calls for DP3.

\paragraph{Physical trials and latency.}
We compare ten-step DP3, one-step MP1, and fixed $1+1$ \method on the four tasks. Each method is evaluated for 20 physical trials per task. DP3 and \method succeed in 14 and 18 trials for cube placement, 16 and 20 for cylinder placement, 12 and 17 for cuboid placement, and 14 and 19 for drawer placement and closing. MP1 achieves $75\%$, $80\%$, $70\%$, and $80\%$ success, respectively. Averaging the four tasks gives $70.00\%$ for DP3, $76.25\%$ for MP1, and $92.50\%$ for \method.

Table~\ref{tab:real_robot} reports the median policy-forward time for each task. MP1's task-level values are $4.71$, $5.39$, $6.08$, and $5.21$\,ms, averaging $5.35$\,ms; \method averages $6.28$\,ms and DP3 $41.43$\,ms. Each mean is the arithmetic average of the four task-level medians. Thus the measured comparison is a $16.25$-point gain over MP1 with $0.93$\,ms additional mean forward latency.

%% file: sections/supplement_results.tex
\section{Complete Simulation Results}
\label{sec:complete_results}
All tables below use the same task definitions and scoring conventions as the main text. We average task scores within each training seed before computing the mean and sample standard deviation over seeds. Each task and seed is evaluated for 200 episodes. Each of the ten methods in Table~\ref{tab:main} contributes 159 task--seed scores ($53\times3$). The seven component controls contribute 378 scores ($7\times18\times3$) and the four nondefault sensitivity settings contribute 180 ($4\times15\times3$). Both comparisons use the matching full-model runs as their reference.

\subsection{Baseline Implementations}
ManiFlow, FreqPolicy, ManiCM, CARP and Consistency Policy use the shared XYZ and robot-state interface, four-step action horizon, two observation frames, and three executed actions. Each trainable stage runs for 3,000 epochs with an effective batch size of 128. ManiCM uses a separately trained diffusion teacher, Consistency Policy uses a separately trained EDM teacher~\cite{karras2022edm}, and CARP uses a separately trained action tokenizer. For CARP, the four action knots are represented on an internal 16-position tokenizer grid and decoded back to four actions. For FreqPolicy, the frequency cutoff schedule is adapted to the four-step horizon.

\paragraph{Timing protocols and coverage.}
The main table uses the designated policy-forward reference timings for DP3, FlowPolicy, MP1, ForeDiffusion and \method. Appendix~\ref{app:simulation} defines the \method forward call. ManiFlow, FreqPolicy, ManiCM, CARP and Consistency Policy use synchronized input-to-CPU-action timing. Their available RTX~4090 task--seed pairs / unique tasks are, respectively, 116/53, 136/47, 134/52, 157/53 and 156/53. Success scores for each method cover all 53 tasks and three training seeds.

\subsection{Training Diversity and Subspace Correction}
Tables~\ref{tab:training} and~\ref{tab:mechanism} give the training-diversity scores and held-out subspace errors plotted in Figs.~\ref{fig:training_diversity} and~\ref{fig:subspace_correction}, respectively.
\input{tables/training_controls}
\input{tables/mechanism_results}
\subsection{Seed and Difficulty Summaries}
Tables~\ref{tab:supp_main_seeds}--\ref{tab:supp_sensitivity_seeds} give the per-seed suite means, Meta-World difficulty groups, and all component and sensitivity settings. The full-model scores on the 18- and 15-task panels are taken from the same three main-method policies.
\input{tables/supp_main_seeds}
\input{tables/supp_difficulty}
\input{tables/supp_component_seeds}
\input{tables/supp_sensitivity_seeds}
\clearpage

\subsection{All 53 Tasks}
Tables~\ref{tab:supp_main_taskwise_1} and~\ref{tab:supp_main_taskwise_2} give per-task results for DP3, FlowPolicy, MP1, ForeDiffusion and \method; Tables~\ref{tab:supp_new_baselines_1} and~\ref{tab:supp_new_baselines_2} give the corresponding results for ManiFlow, FreqPolicy, ManiCM, CARP and Consistency Policy. Tables~\ref{tab:supp_main_task_seeds_1} and~\ref{tab:supp_main_task_seeds_2} also give the main method's individual training-seed scores. Task-wise spreads describe variation across seeds for each task; suite-level spreads are computed from the per-seed task averages.
\input{tables/supp_main_taskwise_1}
\input{tables/supp_main_taskwise_2}
\input{tables/supp_new_baselines_1}
\input{tables/supp_new_baselines_2}
\input{tables/supp_main_task_seeds_1}
\input{tables/supp_main_task_seeds_2}
\clearpage

\subsection{Task-Wise Component and Sensitivity Results}
Tables~\ref{tab:supp_component_taskwise_1} and~\ref{tab:supp_component_taskwise_2} compare component controls on the fixed 18 tasks; Table~\ref{tab:supp_sensitivity_taskwise} compares bridge positions and sampling probabilities on the fixed 15 tasks. Each full-model row gives the common reference for that task.
\input{tables/supp_component_taskwise_1}
\input{tables/supp_component_taskwise_2}
\clearpage
\input{tables/supp_sensitivity_taskwise}
\subsection{Task-Wise Mechanism Audit}
Table~\ref{tab:supp_mechanism_taskwise} gives the held-out action errors for the 18-task seed-1 mechanism panel. Each window uses the same observation-conditioned projectors $P$ and $Q$ to measure the change from the coarse proposal to the fine prediction.
\input{tables/supp_mechanism_taskwise}

%% file: tables/training_controls.tex
\begin{table}[!ht]
\centering
\small
\caption{\textbf{Training diversity with identical $1+1$ deployment.} Four variants use the same fixed 18-task panel, three training seeds, and 200 episodes per task and seed. Scores are mean $\pm$ sample standard deviation.}
\label{tab:training}
\begin{tabular}{lccc}
\toprule
Training variant & Proposals & Fine times & Score (\%)\\
\midrule
Full & $U_1,U_2$ & $25,0$ & $\mathbf{59.08\pm0.99}$\\
Single proposal & $U_1$ & $25,0$ & $57.15\pm1.02$\\
Single fine time & $U_1,U_2$ & $25$ & $57.02\pm0.32$\\
Both removed & $U_1$ & $25$ & $57.57\pm0.35$\\
\bottomrule
\end{tabular}
\end{table}

%% file: tables/mechanism_results.tex
\begin{table}[!ht]
\centering
\small
\setlength{\tabcolsep}{3pt}
\caption{\textbf{Correction within and beyond the proposal subspace.} Normalized full-chunk MSE, averaged over per-task audit means on 18 tasks, training seed 1. Counts indicate tasks with lower error after refinement.}
\label{tab:mechanism}
\begin{tabular}{lccc}
\toprule
Error component & Coarse & Fine & Improved\\
\midrule
Projected ($P$) & $3.813\!\times\!10^{-2}$ & $4.106\!\times\!10^{-3}$ & 18/18\\
Complementary ($Q$) & $5.430\!\times\!10^{-3}$ & $6.173\!\times\!10^{-4}$ & 17/18\\
\bottomrule
\end{tabular}
\end{table}

%% file: tables/supp_main_seeds.tex
\begin{table}[!htbp]
\centering
\small
\caption{\textbf{Per-seed 53-task averages.} Each score averages all tasks equally; each task uses 200 evaluation episodes. The final column is the mean and sample standard deviation across three training seeds.}
\label{tab:supp_main_seeds}
\begin{tabular}{lrrrr}
\toprule
Method & Seed 0 & Seed 1 & Seed 2 & Mean $\pm$ SD\\
\midrule
DP3 & 75.48 & 73.34 & 73.75 & $74.19\pm1.14$\\
FlowPolicy & 74.92 & 73.23 & 72.98 & $73.71\pm1.06$\\
MP1 & 75.80 & 77.20 & 75.84 & $76.28\pm0.80$\\
ForeDiffusion & 74.37 & 75.80 & 75.90 & $75.36\pm0.86$\\
ManiFlow & 70.34 & 70.02 & 70.16 & $70.17\pm0.16$\\
FreqPolicy & 70.14 & 71.01 & 70.96 & $70.70\pm0.49$\\
ManiCM & 67.74 & 67.11 & 67.67 & $67.51\pm0.34$\\
CARP & 49.07 & 49.81 & 50.49 & $49.79\pm0.71$\\
Consistency Policy & 74.30 & 74.93 & 74.34 & $74.53\pm0.35$\\
Ortho2Policy & 77.42 & 77.03 & 77.80 & $77.42\pm0.38$\\
\bottomrule
\end{tabular}
\end{table}

%% file: tables/supp_difficulty.tex
\begin{table}[!htbp]
\centering
\small
\caption{\textbf{Meta-World difficulty groups.} Mean $\pm$ sample standard deviation across three training seeds, with equal task weights within each group.}
\label{tab:supp_difficulty}
\begin{tabular}{lrrrrr}
\toprule
Method & Easy (31) & Medium (6) & Hard (6) & Very Hard (7) & Hard+VH (13)\\
\midrule
DP3 & $91.86\pm2.96$ & $74.28\pm2.87$ & $44.47\pm1.50$ & $27.38\pm4.01$ & $35.27\pm1.48$\\
FlowPolicy & $92.07\pm1.26$ & $66.14\pm1.59$ & $49.11\pm1.28$ & $26.48\pm1.68$ & $36.92\pm1.42$\\
MP1 & $94.82\pm0.16$ & $71.58\pm3.61$ & $49.47\pm2.62$ & $27.62\pm3.82$ & $37.71\pm1.41$\\
ForeDiffusion & $94.67\pm0.12$ & $75.03\pm2.88$ & $44.36\pm1.00$ & $20.52\pm5.39$ & $31.53\pm2.46$\\
ManiFlow & $90.18\pm0.11$ & $59.64\pm1.14$ & $41.92\pm1.76$ & $19.36\pm0.45$ & $29.77\pm0.71$\\
FreqPolicy & $91.59\pm0.84$ & $66.83\pm1.96$ & $40.44\pm1.30$ & $24.83\pm3.70$ & $32.04\pm2.43$\\
ManiCM & $87.34\pm0.54$ & $49.53\pm2.08$ & $38.67\pm2.32$ & $20.83\pm3.77$ & $29.06\pm1.24$\\
CARP & $73.37\pm0.62$ & $25.94\pm1.56$ & $17.11\pm1.77$ & $8.86\pm0.93$ & $12.67\pm0.95$\\
Consistency Policy & $93.12\pm0.43$ & $67.67\pm2.75$ & $46.89\pm2.11$ & $24.48\pm2.21$ & $34.82\pm0.52$\\
Ortho2Policy & $95.49\pm0.07$ & $72.81\pm0.77$ & $51.42\pm1.45$ & $28.31\pm1.16$ & $38.97\pm1.29$\\
\bottomrule
\end{tabular}
\end{table}

%% file: tables/supp_component_seeds.tex
\begin{table}[!htbp]
\centering
\small
\caption{\textbf{All component controls on the fixed 18 tasks.} Three policy-training seeds, 200 episodes per task and seed. The complete model reuses its main-table runs. The last column is full minus control in percentage points.}
\label{tab:supp_component_seeds}
\begin{tabular}{lrrrrr}
\toprule
Variant & Seed 0 & Seed 1 & Seed 2 & Mean $\pm$ SD & Gap\\
\midrule
Full & 59.08 & 58.10 & 60.07 & $59.08\pm0.99$ & 0.00\\
Fixed basis & 57.40 & 56.81 & 57.49 & $57.23\pm0.37$ & 1.85\\
Full rank & 58.60 & 56.97 & 58.03 & $57.87\pm0.82$ & 1.22\\
No bridge noise & 58.00 & 57.85 & 58.11 & $57.99\pm0.13$ & 1.10\\
Single proposal & 55.97 & 57.67 & 57.81 & $57.15\pm1.02$ & 1.94\\
Single fine time & 57.39 & 56.88 & 56.79 & $57.02\pm0.32$ & 2.06\\
Both removed & 57.42 & 57.32 & 57.97 & $57.57\pm0.35$ & 1.51\\
No proposal input & 56.85 & 57.39 & 57.86 & $57.37\pm0.51$ & 1.72\\
\bottomrule
\end{tabular}
\end{table}

%% file: tables/supp_sensitivity_seeds.tex
\begin{table}[!htbp]
\centering
\small
\caption{\textbf{All sensitivity settings on the fixed 15 tasks.} Three policy-training seeds, 200 episodes per task and seed. The default setting reuses the mainline. $p$ is the probability of the lower-noise fine training state.}
\label{tab:supp_sensitivity_seeds}
\begin{tabular}{lrrrrr}
\toprule
$b$ & $p$ & Seed 0 & Seed 1 & Seed 2 & Mean $\pm$ SD\\
\midrule
25 & 0.5 & 59.70 & 59.22 & 60.32 & $59.74\pm0.55$\\
15 & 0.5 & 58.63 & 58.70 & 57.50 & $58.28\pm0.67$\\
35 & 0.5 & 57.07 & 58.73 & 59.43 & $58.41\pm1.22$\\
25 & 0.25 & 58.32 & 58.87 & 58.02 & $58.40\pm0.43$\\
25 & 0.75 & 57.88 & 57.58 & 58.38 & $57.95\pm0.40$\\
\bottomrule
\end{tabular}
\end{table}

%% file: tables/supp_main_taskwise_1.tex
\begin{table}[!htbp]
\centering
\small
\caption{\textbf{Per-task comparison (1/2).} All values are percentages: mean $\pm$ sample standard deviation over three training seeds, 200 episodes per task and seed.}
\label{tab:supp_main_taskwise_1}
\begin{tabular}{lrrrrr}
\toprule
Task & DP3 & FlowPolicy & MP1 & ForeDiffusion & Ortho2Policy\\
\midrule
Adroit Door & $47.50\pm7.09$ & $42.83\pm2.52$ & $49.17\pm3.01$ & $52.83\pm2.02$ & $61.00\pm2.50$\\
Adroit Hammer & $96.50\pm3.28$ & $91.83\pm0.29$ & $94.83\pm1.15$ & $100.00\pm0.00$ & $100.00\pm0.00$\\
Adroit Pen & $36.17\pm5.86$ & $41.00\pm0.87$ & $39.83\pm1.15$ & $46.33\pm4.51$ & $38.33\pm2.27$\\
Assembly & $85.00\pm3.77$ & $86.00\pm1.80$ & $85.17\pm5.51$ & $81.33\pm6.53$ & $80.50\pm0.00$\\
Basketball & $99.83\pm0.29$ & $52.33\pm30.99$ & $90.33\pm2.25$ & $99.83\pm0.29$ & $100.00\pm0.00$\\
Bin Picking & $47.67\pm14.49$ & $23.83\pm4.04$ & $47.17\pm12.58$ & $47.50\pm27.35$ & $41.50\pm1.80$\\
Box Close & $74.17\pm7.59$ & $61.67\pm8.81$ & $68.17\pm2.93$ & $65.50\pm9.99$ & $81.17\pm0.76$\\
Button Press & $99.83\pm0.29$ & $99.67\pm0.58$ & $100.00\pm0.00$ & $100.00\pm0.00$ & $100.00\pm0.00$\\
Button Press Topdown & $100.00\pm0.00$ & $99.67\pm0.58$ & $100.00\pm0.00$ & $100.00\pm0.00$ & $100.00\pm0.00$\\
Button Press Topdown Wall & $100.00\pm0.00$ & $99.83\pm0.29$ & $99.83\pm0.29$ & $100.00\pm0.00$ & $100.00\pm0.00$\\
Button Press Wall & $99.83\pm0.29$ & $97.83\pm1.26$ & $100.00\pm0.00$ & $99.83\pm0.29$ & $100.00\pm0.00$\\
Coffee Button & $100.00\pm0.00$ & $99.83\pm0.29$ & $100.00\pm0.00$ & $100.00\pm0.00$ & $100.00\pm0.00$\\
Coffee Pull & $83.17\pm3.33$ & $82.83\pm1.15$ & $88.17\pm2.89$ & $87.33\pm0.58$ & $88.17\pm0.29$\\
Coffee Push & $85.00\pm9.34$ & $93.50\pm0.87$ & $95.00\pm2.18$ & $85.33\pm4.91$ & $94.33\pm2.25$\\
Dial Turn & $75.17\pm1.76$ & $69.33\pm1.53$ & $74.50\pm12.22$ & $70.17\pm4.01$ & $78.50\pm1.00$\\
Disassemble & $28.50\pm49.36$ & $75.33\pm5.35$ & $86.67\pm1.26$ & $87.33\pm3.25$ & $89.83\pm1.26$\\
Door Close & $76.50\pm21.60$ & $99.83\pm0.29$ & $100.00\pm0.00$ & $100.00\pm0.00$ & $100.00\pm0.00$\\
Door Lock & $93.00\pm1.00$ & $97.33\pm1.04$ & $93.50\pm6.06$ & $92.67\pm6.25$ & $92.33\pm0.58$\\
Door Open & $100.00\pm0.00$ & $96.00\pm1.32$ & $100.00\pm0.00$ & $100.00\pm0.00$ & $100.00\pm0.00$\\
Door Unlock & $99.33\pm0.58$ & $99.50\pm0.50$ & $99.67\pm0.29$ & $99.83\pm0.29$ & $100.00\pm0.00$\\
Drawer Close & $100.00\pm0.00$ & $99.83\pm0.29$ & $100.00\pm0.00$ & $100.00\pm0.00$ & $100.00\pm0.00$\\
Drawer Open & $100.00\pm0.00$ & $99.67\pm0.58$ & $100.00\pm0.00$ & $100.00\pm0.00$ & $100.00\pm0.00$\\
Faucet Close & $100.00\pm0.00$ & $99.83\pm0.29$ & $100.00\pm0.00$ & $100.00\pm0.00$ & $100.00\pm0.00$\\
Faucet Open & $100.00\pm0.00$ & $99.83\pm0.29$ & $100.00\pm0.00$ & $100.00\pm0.00$ & $100.00\pm0.00$\\
Hammer & $79.67\pm6.60$ & $74.50\pm1.00$ & $77.67\pm8.58$ & $86.50\pm6.87$ & $83.00\pm0.00$\\
Hand Insert & $10.33\pm1.53$ & $26.00\pm16.53$ & $6.00\pm0.87$ & $9.00\pm2.60$ & $15.83\pm4.48$\\
Handle Press & $99.00\pm1.00$ & $99.67\pm0.58$ & $99.67\pm0.29$ & $100.00\pm0.00$ & $100.00\pm0.00$\\
\bottomrule
\end{tabular}
\end{table}

%% file: tables/supp_main_taskwise_2.tex
\begin{table}[!htbp]
\centering
\small
\caption{\textbf{Per-task comparison (2/2).} All values are percentages: mean $\pm$ sample standard deviation over three training seeds, 200 episodes per task and seed.}
\label{tab:supp_main_taskwise_2}
\begin{tabular}{lrrrrr}
\toprule
Task & DP3 & FlowPolicy & MP1 & ForeDiffusion & Ortho2Policy\\
\midrule
Handle Press Side & $100.00\pm0.00$ & $99.83\pm0.29$ & $100.00\pm0.00$ & $100.00\pm0.00$ & $100.00\pm0.00$\\
Handle Pull & $38.83\pm2.25$ & $45.67\pm13.65$ & $40.17\pm1.04$ & $28.83\pm3.33$ & $33.00\pm2.78$\\
Handle Pull Side & $71.67\pm1.76$ & $47.50\pm4.82$ & $57.83\pm1.61$ & $68.83\pm1.26$ & $72.00\pm0.87$\\
Lever Pull & $74.33\pm6.83$ & $72.50\pm4.58$ & $87.17\pm3.75$ & $78.33\pm7.85$ & $78.17\pm1.53$\\
Peg Insert Side & $73.33\pm4.75$ & $73.00\pm3.00$ & $78.00\pm1.50$ & $72.17\pm1.26$ & $67.83\pm1.76$\\
Peg Unplug Side & $74.67\pm2.31$ & $72.50\pm1.50$ & $80.67\pm4.07$ & $77.50\pm6.06$ & $83.17\pm1.04$\\
Pick Out Of Hole & $19.33\pm4.16$ & $9.50\pm4.92$ & $20.83\pm4.73$ & $23.17\pm2.52$ & $33.50\pm0.87$\\
Pick Place & $47.83\pm0.76$ & $55.67\pm3.82$ & $55.33\pm4.16$ & $0.50\pm0.87$ & $42.50\pm0.50$\\
Pick Place Wall & $79.67\pm4.93$ & $81.00\pm1.00$ & $78.67\pm5.20$ & $80.33\pm2.08$ & $81.17\pm0.76$\\
Plate Slide & $100.00\pm0.00$ & $100.00\pm0.00$ & $100.00\pm0.00$ & $100.00\pm0.00$ & $100.00\pm0.00$\\
Plate Slide Back & $100.00\pm0.00$ & $96.00\pm3.04$ & $99.50\pm0.50$ & $100.00\pm0.00$ & $100.00\pm0.00$\\
Plate Slide Back Side & $100.00\pm0.00$ & $99.83\pm0.29$ & $100.00\pm0.00$ & $100.00\pm0.00$ & $100.00\pm0.00$\\
Plate Slide Side & $99.83\pm0.29$ & $100.00\pm0.00$ & $100.00\pm0.00$ & $100.00\pm0.00$ & $100.00\pm0.00$\\
Push & $48.50\pm1.80$ & $49.67\pm0.76$ & $56.83\pm4.16$ & $53.67\pm1.04$ & $54.17\pm1.26$\\
Push Back & $47.33\pm13.61$ & $40.83\pm5.03$ & $36.67\pm8.22$ & $43.17\pm11.15$ & $43.17\pm3.25$\\
Push Wall & $77.67\pm9.07$ & $54.83\pm3.18$ & $66.83\pm3.75$ & $86.50\pm3.00$ & $62.50\pm1.32$\\
Reach & $10.33\pm1.89$ & $11.83\pm2.52$ & $10.83\pm2.02$ & $10.17\pm2.08$ & $12.83\pm0.29$\\
Reach Wall & $56.83\pm1.53$ & $63.83\pm5.80$ & $66.00\pm8.05$ & $52.00\pm6.93$ & $58.00\pm1.80$\\
Shelf Place & $37.67\pm10.32$ & $38.67\pm11.98$ & $40.17\pm4.75$ & $39.33\pm9.75$ & $61.83\pm4.54$\\
Soccer & $8.83\pm1.53$ & $17.67\pm1.89$ & $16.50\pm0.50$ & $10.17\pm1.53$ & $8.83\pm0.29$\\
Stick Pull & $57.00\pm2.18$ & $68.33\pm0.76$ & $65.50\pm3.61$ & $62.00\pm3.04$ & $68.00\pm5.00$\\
Stick Push & $97.17\pm3.01$ & $99.00\pm1.00$ & $97.33\pm0.76$ & $99.50\pm0.87$ & $100.00\pm0.00$\\
Sweep & $67.17\pm1.89$ & $71.67\pm1.26$ & $64.50\pm3.04$ & $66.00\pm2.18$ & $64.50\pm1.32$\\
Sweep Into & $28.00\pm5.00$ & $28.50\pm2.50$ & $28.17\pm8.52$ & $30.33\pm7.91$ & $33.50\pm0.87$\\
Window Close & $100.00\pm0.00$ & $99.67\pm0.58$ & $100.00\pm0.00$ & $100.00\pm0.00$ & $100.00\pm0.00$\\
Window Open & $99.83\pm0.29$ & $99.83\pm0.29$ & $100.00\pm0.00$ & $100.00\pm0.00$ & $100.00\pm0.00$\\
\bottomrule
\end{tabular}
\end{table}

%% file: tables/supp_new_baselines_1.tex
\begin{table}[!htbp]
\centering
\small
\caption{\textbf{Per-task results for ManiFlow, FreqPolicy, ManiCM, CARP and Consistency Policy (1/2).} Mean $\pm$ sample standard deviation over three training seeds; 200 episodes per task and seed.}
\label{tab:supp_new_baselines_1}
\begin{tabular}{lrrrrr}
\toprule
Task & ManiFlow & FreqPolicy & ManiCM & CARP & Consistency Policy\\
\midrule
Adroit Door & $57.50\pm3.12$ & $30.08\pm2.18$ & $57.25\pm2.82$ & $8.50\pm1.32$ & $64.00\pm8.15$\\
Adroit Hammer & $87.67\pm3.40$ & $27.33\pm12.39$ & $99.00\pm1.73$ & $21.33\pm9.75$ & $99.33\pm1.15$\\
Adroit Pen & $33.58\pm4.96$ & $33.25\pm1.89$ & $39.00\pm3.04$ & $14.08\pm6.76$ & $41.08\pm1.38$\\
Assembly & $58.83\pm4.37$ & $69.00\pm1.32$ & $66.67\pm9.29$ & $14.67\pm10.61$ & $67.33\pm2.84$\\
Basketball & $99.83\pm0.29$ & $99.83\pm0.29$ & $0.00\pm0.00$ & $38.17\pm4.91$ & $99.67\pm0.29$\\
Bin Picking & $19.17\pm4.31$ & $42.50\pm26.54$ & $28.17\pm8.61$ & $10.83\pm7.08$ & $29.00\pm6.61$\\
Box Close & $62.50\pm0.87$ & $53.17\pm9.65$ & $68.00\pm5.29$ & $27.67\pm3.88$ & $69.67\pm2.75$\\
Button Press & $100.00\pm0.00$ & $100.00\pm0.00$ & $100.00\pm0.00$ & $100.00\pm0.00$ & $100.00\pm0.00$\\
Button Press Topdown & $97.67\pm1.04$ & $97.00\pm0.50$ & $99.67\pm0.58$ & $79.50\pm5.68$ & $99.33\pm1.15$\\
Button Press Topdown Wall & $95.50\pm6.50$ & $99.33\pm0.58$ & $100.00\pm0.00$ & $75.33\pm8.52$ & $100.00\pm0.00$\\
Button Press Wall & $99.50\pm0.50$ & $100.00\pm0.00$ & $99.00\pm0.87$ & $95.67\pm2.25$ & $100.00\pm0.00$\\
Coffee Button & $100.00\pm0.00$ & $100.00\pm0.00$ & $100.00\pm0.00$ & $88.67\pm4.04$ & $100.00\pm0.00$\\
Coffee Pull & $80.50\pm2.65$ & $74.83\pm6.33$ & $74.33\pm7.52$ & $45.50\pm8.23$ & $79.83\pm5.35$\\
Coffee Push & $82.33\pm5.69$ & $72.83\pm9.45$ & $82.67\pm9.88$ & $31.33\pm8.52$ & $87.83\pm6.33$\\
Dial Turn & $85.33\pm4.51$ & $91.00\pm7.09$ & $71.33\pm7.11$ & $39.50\pm5.22$ & $64.33\pm1.89$\\
Disassemble & $70.17\pm5.03$ & $84.17\pm0.76$ & $53.83\pm7.49$ & $37.17\pm8.52$ & $80.67\pm11.58$\\
Door Close & $100.00\pm0.00$ & $100.00\pm0.00$ & $100.00\pm0.00$ & $96.50\pm6.06$ & $100.00\pm0.00$\\
Door Lock & $83.17\pm10.77$ & $91.83\pm6.79$ & $99.50\pm0.50$ & $67.83\pm8.61$ & $91.00\pm2.65$\\
Door Open & $100.00\pm0.00$ & $99.83\pm0.29$ & $99.50\pm0.87$ & $95.50\pm0.50$ & $98.83\pm1.61$\\
Door Unlock & $88.17\pm9.12$ & $100.00\pm0.00$ & $99.50\pm0.50$ & $83.67\pm10.40$ & $99.50\pm0.00$\\
Drawer Close & $100.00\pm0.00$ & $100.00\pm0.00$ & $100.00\pm0.00$ & $85.67\pm11.27$ & $100.00\pm0.00$\\
Drawer Open & $100.00\pm0.00$ & $100.00\pm0.00$ & $100.00\pm0.00$ & $90.17\pm3.01$ & $100.00\pm0.00$\\
Faucet Close & $99.67\pm0.29$ & $100.00\pm0.00$ & $100.00\pm0.00$ & $88.83\pm5.30$ & $100.00\pm0.00$\\
Faucet Open & $100.00\pm0.00$ & $100.00\pm0.00$ & $100.00\pm0.00$ & $93.33\pm2.08$ & $100.00\pm0.00$\\
Hammer & $72.33\pm7.29$ & $79.00\pm4.77$ & $73.33\pm1.04$ & $39.17\pm6.29$ & $75.50\pm2.65$\\
Hand Insert & $4.67\pm1.26$ & $11.33\pm3.82$ & $15.00\pm2.65$ & $3.67\pm0.76$ & $11.00\pm3.00$\\
Handle Press & $100.00\pm0.00$ & $100.00\pm0.00$ & $100.00\pm0.00$ & $97.17\pm2.84$ & $100.00\pm0.00$\\
\bottomrule
\end{tabular}
\end{table}

%% file: tables/supp_new_baselines_2.tex
\begin{table}[!htbp]
\centering
\small
\caption{\textbf{Per-task results for ManiFlow, FreqPolicy, ManiCM, CARP and Consistency Policy (2/2).} Mean $\pm$ sample standard deviation over three training seeds; 200 episodes per task and seed.}
\label{tab:supp_new_baselines_2}
\begin{tabular}{lrrrrr}
\toprule
Task & ManiFlow & FreqPolicy & ManiCM & CARP & Consistency Policy\\
\midrule
Handle Press Side & $100.00\pm0.00$ & $100.00\pm0.00$ & $100.00\pm0.00$ & $97.33\pm3.40$ & $100.00\pm0.00$\\
Handle Pull & $28.17\pm5.62$ & $55.33\pm13.65$ & $16.17\pm2.36$ & $6.00\pm3.50$ & $29.00\pm7.00$\\
Handle Pull Side & $61.50\pm2.78$ & $74.00\pm1.32$ & $63.50\pm11.26$ & $9.67\pm3.33$ & $80.83\pm3.33$\\
Lever Pull & $63.67\pm4.91$ & $68.00\pm3.61$ & $64.67\pm6.21$ & $20.83\pm2.08$ & $73.83\pm5.51$\\
Peg Insert Side & $51.00\pm5.63$ & $50.50\pm6.54$ & $59.17\pm3.75$ & $9.50\pm3.91$ & $69.83\pm6.11$\\
Peg Unplug Side & $61.17\pm10.26$ & $73.00\pm3.04$ & $42.50\pm3.12$ & $36.00\pm3.04$ & $74.33\pm9.07$\\
Pick Out Of Hole & $7.83\pm1.76$ & $31.00\pm3.46$ & $13.83\pm7.82$ & $0.00\pm0.00$ & $21.00\pm7.86$\\
Pick Place & $35.50\pm3.04$ & $25.00\pm1.00$ & $30.83\pm3.51$ & $4.83\pm0.76$ & $38.17\pm2.75$\\
Pick Place Wall & $63.00\pm1.73$ & $56.83\pm3.40$ & $48.50\pm2.60$ & $9.17\pm2.57$ & $73.67\pm1.44$\\
Plate Slide & $100.00\pm0.00$ & $100.00\pm0.00$ & $100.00\pm0.00$ & $85.33\pm8.50$ & $100.00\pm0.00$\\
Plate Slide Back & $96.17\pm3.33$ & $100.00\pm0.00$ & $100.00\pm0.00$ & $97.67\pm3.62$ & $94.67\pm8.81$\\
Plate Slide Back Side & $100.00\pm0.00$ & $100.00\pm0.00$ & $100.00\pm0.00$ & $100.00\pm0.00$ & $100.00\pm0.00$\\
Plate Slide Side & $100.00\pm0.00$ & $100.00\pm0.00$ & $100.00\pm0.00$ & $100.00\pm0.00$ & $99.83\pm0.29$\\
Push & $44.17\pm1.53$ & $39.00\pm4.09$ & $47.17\pm4.04$ & $17.83\pm4.51$ & $56.00\pm0.00$\\
Push Back & $49.67\pm2.75$ & $41.67\pm3.33$ & $36.00\pm8.85$ & $22.33\pm1.04$ & $47.50\pm4.00$\\
Push Wall & $43.67\pm11.68$ & $63.33\pm7.49$ & $18.17\pm1.26$ & $45.00\pm5.68$ & $65.17\pm16.77$\\
Reach & $12.50\pm1.50$ & $13.00\pm1.32$ & $11.33\pm1.76$ & $12.67\pm0.76$ & $12.17\pm2.08$\\
Reach Wall & $58.17\pm6.43$ & $54.83\pm7.01$ & $43.67\pm3.33$ & $35.83\pm2.52$ & $60.00\pm5.20$\\
Shelf Place & $28.83\pm4.19$ & $17.33\pm3.55$ & $30.33\pm5.39$ & $1.33\pm1.26$ & $34.50\pm6.95$\\
Soccer & $6.17\pm2.75$ & $9.33\pm1.53$ & $10.67\pm1.76$ & $7.67\pm1.04$ & $12.50\pm1.80$\\
Stick Pull & $77.17\pm4.65$ & $58.50\pm6.24$ & $61.33\pm3.33$ & $32.17\pm2.75$ & $77.00\pm1.00$\\
Stick Push & $97.33\pm2.02$ & $95.67\pm4.25$ & $99.83\pm0.29$ & $96.50\pm1.80$ & $99.00\pm1.73$\\
Sweep & $40.67\pm1.89$ & $47.83\pm3.79$ & $31.00\pm4.00$ & $31.50\pm2.60$ & $48.17\pm1.61$\\
Sweep Into & $15.00\pm2.60$ & $17.67\pm10.68$ & $33.33\pm10.02$ & $9.50\pm2.18$ & $24.83\pm10.30$\\
Window Close & $100.00\pm0.00$ & $100.00\pm0.00$ & $100.00\pm0.00$ & $99.83\pm0.29$ & $100.00\pm0.00$\\
Window Open & $99.67\pm0.58$ & $99.17\pm0.29$ & $90.17\pm8.08$ & $80.83\pm5.86$ & $100.00\pm0.00$\\
\bottomrule
\end{tabular}
\end{table}

%% file: tables/supp_main_task_seeds_1.tex
\begin{table}[!htbp]
\centering
\small
\caption{\textbf{Main-method task scores by training seed (1/2).} Percentages with 200 episodes per task and seed.}
\label{tab:supp_main_task_seeds_1}
\begin{tabular}{lrrrr}
\toprule
Task & Seed 0 & Seed 1 & Seed 2 & Mean $\pm$ SD\\
\midrule
Adroit Door & 63.50 & 58.50 & 61.00 & $61.00\pm2.50$\\
Adroit Hammer & 100.00 & 100.00 & 100.00 & $100.00\pm0.00$\\
Adroit Pen & 40.00 & 39.25 & 35.75 & $38.33\pm2.27$\\
Assembly & 80.50 & 80.50 & 80.50 & $80.50\pm0.00$\\
Basketball & 100.00 & 100.00 & 100.00 & $100.00\pm0.00$\\
Bin Picking & 43.50 & 40.00 & 41.00 & $41.50\pm1.80$\\
Box Close & 80.50 & 82.00 & 81.00 & $81.17\pm0.76$\\
Button Press & 100.00 & 100.00 & 100.00 & $100.00\pm0.00$\\
Button Press Topdown & 100.00 & 100.00 & 100.00 & $100.00\pm0.00$\\
Button Press Topdown Wall & 100.00 & 100.00 & 100.00 & $100.00\pm0.00$\\
Button Press Wall & 100.00 & 100.00 & 100.00 & $100.00\pm0.00$\\
Coffee Button & 100.00 & 100.00 & 100.00 & $100.00\pm0.00$\\
Coffee Pull & 88.00 & 88.00 & 88.50 & $88.17\pm0.29$\\
Coffee Push & 92.00 & 94.50 & 96.50 & $94.33\pm2.25$\\
Dial Turn & 78.50 & 77.50 & 79.50 & $78.50\pm1.00$\\
Disassemble & 88.50 & 90.00 & 91.00 & $89.83\pm1.26$\\
Door Close & 100.00 & 100.00 & 100.00 & $100.00\pm0.00$\\
Door Lock & 92.00 & 92.00 & 93.00 & $92.33\pm0.58$\\
Door Open & 100.00 & 100.00 & 100.00 & $100.00\pm0.00$\\
Door Unlock & 100.00 & 100.00 & 100.00 & $100.00\pm0.00$\\
Drawer Close & 100.00 & 100.00 & 100.00 & $100.00\pm0.00$\\
Drawer Open & 100.00 & 100.00 & 100.00 & $100.00\pm0.00$\\
Faucet Close & 100.00 & 100.00 & 100.00 & $100.00\pm0.00$\\
Faucet Open & 100.00 & 100.00 & 100.00 & $100.00\pm0.00$\\
Hammer & 83.00 & 83.00 & 83.00 & $83.00\pm0.00$\\
Hand Insert & 13.00 & 13.50 & 21.00 & $15.83\pm4.48$\\
Handle Press & 100.00 & 100.00 & 100.00 & $100.00\pm0.00$\\
\bottomrule
\end{tabular}
\end{table}

%% file: tables/supp_main_task_seeds_2.tex
\begin{table}[!htbp]
\centering
\small
\caption{\textbf{Main-method task scores by training seed (2/2).} Percentages with 200 episodes per task and seed.}
\label{tab:supp_main_task_seeds_2}
\begin{tabular}{lrrrr}
\toprule
Task & Seed 0 & Seed 1 & Seed 2 & Mean $\pm$ SD\\
\midrule
Handle Press Side & 100.00 & 100.00 & 100.00 & $100.00\pm0.00$\\
Handle Pull & 35.50 & 33.50 & 30.00 & $33.00\pm2.78$\\
Handle Pull Side & 71.50 & 71.50 & 73.00 & $72.00\pm0.87$\\
Lever Pull & 79.50 & 76.50 & 78.50 & $78.17\pm1.53$\\
Peg Insert Side & 69.50 & 68.00 & 66.00 & $67.83\pm1.76$\\
Peg Unplug Side & 84.00 & 83.50 & 82.00 & $83.17\pm1.04$\\
Pick Out Of Hole & 32.50 & 34.00 & 34.00 & $33.50\pm0.87$\\
Pick Place & 42.50 & 42.00 & 43.00 & $42.50\pm0.50$\\
Pick Place Wall & 81.00 & 82.00 & 80.50 & $81.17\pm0.76$\\
Plate Slide & 100.00 & 100.00 & 100.00 & $100.00\pm0.00$\\
Plate Slide Back & 100.00 & 100.00 & 100.00 & $100.00\pm0.00$\\
Plate Slide Back Side & 100.00 & 100.00 & 100.00 & $100.00\pm0.00$\\
Plate Slide Side & 100.00 & 100.00 & 100.00 & $100.00\pm0.00$\\
Push & 54.00 & 53.00 & 55.50 & $54.17\pm1.26$\\
Push Back & 43.00 & 40.00 & 46.50 & $43.17\pm3.25$\\
Push Wall & 63.50 & 61.00 & 63.00 & $62.50\pm1.32$\\
Reach & 13.00 & 12.50 & 13.00 & $12.83\pm0.29$\\
Reach Wall & 56.50 & 57.50 & 60.00 & $58.00\pm1.80$\\
Shelf Place & 58.50 & 60.00 & 67.00 & $61.83\pm4.54$\\
Soccer & 9.00 & 9.00 & 8.50 & $8.83\pm0.29$\\
Stick Pull & 68.00 & 63.00 & 73.00 & $68.00\pm5.00$\\
Stick Push & 100.00 & 100.00 & 100.00 & $100.00\pm0.00$\\
Sweep & 65.00 & 63.00 & 65.50 & $64.50\pm1.32$\\
Sweep Into & 34.00 & 34.00 & 32.50 & $33.50\pm0.87$\\
Window Close & 100.00 & 100.00 & 100.00 & $100.00\pm0.00$\\
Window Open & 100.00 & 100.00 & 100.00 & $100.00\pm0.00$\\
\bottomrule
\end{tabular}
\end{table}

%% file: tables/supp_component_taskwise_1.tex
\begin{table}[!htbp]
\centering
\small
\caption{\textbf{Component controls by task (1/2).} Fixed 18-task panel, three training seeds and 200 episodes per task and seed. Full is repeated as a common reference.}
\label{tab:supp_component_taskwise_1}
\begin{tabular}{lrrrr}
\toprule
Task & Full & No proposal input & Fixed basis & Full rank\\
\midrule
Adroit Door & $61.00\pm2.50$ & $59.17\pm4.91$ & $56.92\pm2.55$ & $62.58\pm5.55$\\
Adroit Pen & $38.33\pm2.27$ & $39.08\pm2.70$ & $41.42\pm2.77$ & $43.00\pm2.00$\\
Bin Picking & $41.50\pm1.80$ & $39.00\pm3.04$ & $38.00\pm2.78$ & $35.83\pm5.01$\\
Box Close & $81.17\pm0.76$ & $81.17\pm1.04$ & $80.00\pm1.80$ & $79.83\pm0.76$\\
Coffee Push & $94.33\pm2.25$ & $94.17\pm0.29$ & $94.33\pm0.29$ & $94.67\pm1.53$\\
Dial Turn & $78.50\pm1.00$ & $72.67\pm1.61$ & $76.67\pm2.75$ & $76.00\pm1.32$\\
Hand Insert & $15.83\pm4.48$ & $14.67\pm3.88$ & $12.67\pm2.08$ & $14.50\pm2.18$\\
Handle Pull & $33.00\pm2.78$ & $30.50\pm1.50$ & $32.17\pm1.26$ & $34.67\pm0.58$\\
Handle Pull Side & $72.00\pm0.87$ & $72.50\pm0.87$ & $72.17\pm1.76$ & $69.67\pm0.76$\\
Lever Pull & $78.17\pm1.53$ & $76.50\pm2.65$ & $75.83\pm2.02$ & $76.00\pm1.00$\\
Peg Insert Side & $67.83\pm1.76$ & $63.83\pm4.65$ & $63.83\pm1.89$ & $62.17\pm3.25$\\
Peg Unplug Side & $83.17\pm1.04$ & $80.83\pm1.89$ & $81.67\pm1.26$ & $81.50\pm2.78$\\
Pick Out Of Hole & $33.50\pm0.87$ & $32.33\pm1.15$ & $30.33\pm3.82$ & $31.83\pm4.37$\\
Push & $54.17\pm1.26$ & $53.67\pm0.76$ & $53.33\pm0.29$ & $53.17\pm0.29$\\
Push Back & $43.17\pm3.25$ & $40.50\pm1.73$ & $40.50\pm1.32$ & $40.67\pm2.36$\\
Reach Wall & $58.00\pm1.80$ & $56.17\pm1.53$ & $57.17\pm0.58$ & $56.00\pm1.50$\\
Shelf Place & $61.83\pm4.54$ & $60.00\pm2.29$ & $59.00\pm1.80$ & $61.17\pm1.15$\\
Stick Pull & $68.00\pm5.00$ & $65.83\pm2.52$ & $64.17\pm1.26$ & $68.33\pm1.61$\\
\bottomrule
\end{tabular}
\end{table}

%% file: tables/supp_component_taskwise_2.tex
\begin{table}[!htbp]
\centering
\small
\caption{\textbf{Component controls by task (2/2).} Fixed 18-task panel, three training seeds and 200 episodes per task and seed. Full is repeated as a common reference.}
\label{tab:supp_component_taskwise_2}
\begin{tabular}{lrrrrr}
\toprule
Task & Full & No bridge noise & Single proposal & Single fine time & Both removed\\
\midrule
Adroit Door & $61.00\pm2.50$ & $60.33\pm1.88$ & $57.58\pm1.84$ & $55.92\pm2.93$ & $59.50\pm3.85$\\
Adroit Pen & $38.33\pm2.27$ & $41.58\pm2.40$ & $38.58\pm3.17$ & $37.42\pm1.13$ & $42.08\pm0.88$\\
Bin Picking & $41.50\pm1.80$ & $41.17\pm3.82$ & $41.17\pm3.25$ & $44.33\pm2.25$ & $40.33\pm1.04$\\
Box Close & $81.17\pm0.76$ & $80.50\pm1.50$ & $81.00\pm1.32$ & $81.67\pm2.57$ & $80.67\pm2.08$\\
Coffee Push & $94.33\pm2.25$ & $93.50\pm0.50$ & $94.00\pm1.00$ & $93.83\pm0.58$ & $93.83\pm0.29$\\
Dial Turn & $78.50\pm1.00$ & $77.00\pm3.00$ & $75.50\pm3.46$ & $76.33\pm2.25$ & $74.50\pm1.32$\\
Hand Insert & $15.83\pm4.48$ & $15.17\pm1.53$ & $14.67\pm2.25$ & $14.67\pm2.08$ & $13.50\pm0.87$\\
Handle Pull & $33.00\pm2.78$ & $32.50\pm3.04$ & $31.67\pm1.89$ & $30.83\pm2.25$ & $31.17\pm2.52$\\
Handle Pull Side & $72.00\pm0.87$ & $72.33\pm1.26$ & $70.33\pm1.26$ & $71.17\pm1.61$ & $70.67\pm2.08$\\
Lever Pull & $78.17\pm1.53$ & $75.50\pm1.32$ & $76.17\pm1.76$ & $73.50\pm1.00$ & $74.00\pm1.80$\\
Peg Insert Side & $67.83\pm1.76$ & $66.33\pm1.15$ & $62.33\pm3.25$ & $65.17\pm1.76$ & $63.17\pm1.15$\\
Peg Unplug Side & $83.17\pm1.04$ & $78.83\pm2.02$ & $80.83\pm2.25$ & $81.17\pm1.89$ & $82.33\pm1.26$\\
Pick Out Of Hole & $33.50\pm0.87$ & $31.33\pm3.82$ & $30.50\pm2.18$ & $28.50\pm1.73$ & $32.50\pm0.50$\\
Push & $54.17\pm1.26$ & $53.00\pm0.87$ & $54.17\pm0.58$ & $52.83\pm0.29$ & $52.67\pm0.58$\\
Push Back & $43.17\pm3.25$ & $41.33\pm2.75$ & $40.50\pm1.32$ & $42.17\pm0.76$ & $41.67\pm1.26$\\
Reach Wall & $58.00\pm1.80$ & $56.00\pm2.18$ & $56.00\pm2.60$ & $54.67\pm2.75$ & $57.50\pm1.00$\\
Shelf Place & $61.83\pm4.54$ & $61.33\pm2.36$ & $59.83\pm1.53$ & $61.33\pm2.36$ & $59.50\pm2.29$\\
Stick Pull & $68.00\pm5.00$ & $66.00\pm1.50$ & $63.83\pm1.26$ & $60.83\pm2.47$ & $66.67\pm0.76$\\
\bottomrule
\end{tabular}
\end{table}

%% file: tables/supp_sensitivity_taskwise.tex
\begin{table}[!htbp]
\centering
\small
\caption{\textbf{Sensitivity by task.} Fixed 15-task panel. Column labels are $(b,p)$; values are mean $\pm$ sample standard deviation over three training seeds, with 200 episodes per task and seed.}
\label{tab:supp_sensitivity_taskwise}
\begin{tabular}{lrrrrr}
\toprule
Task & $(25,1/2)$ & $(15,1/2)$ & $(35,1/2)$ & $(25,1/4)$ & $(25,3/4)$\\
\midrule
Adroit Door & $61.00\pm2.50$ & $60.08\pm2.27$ & $62.42\pm2.32$ & $59.25\pm5.63$ & $60.25\pm4.36$\\
Adroit Pen & $38.33\pm2.27$ & $39.08\pm1.88$ & $36.92\pm6.83$ & $42.75\pm5.17$ & $42.00\pm4.09$\\
Bin Picking & $41.50\pm1.80$ & $39.33\pm2.02$ & $40.50\pm6.00$ & $39.83\pm1.26$ & $37.67\pm2.02$\\
Box Close & $81.17\pm0.76$ & $79.67\pm2.36$ & $79.67\pm0.76$ & $79.67\pm1.26$ & $79.67\pm1.26$\\
Coffee Push & $94.33\pm2.25$ & $95.33\pm0.29$ & $94.67\pm2.25$ & $95.17\pm1.26$ & $94.83\pm0.76$\\
Dial Turn & $78.50\pm1.00$ & $78.83\pm1.76$ & $75.33\pm0.76$ & $74.67\pm3.82$ & $76.83\pm1.61$\\
Hand Insert & $15.83\pm4.48$ & $14.00\pm1.32$ & $14.83\pm3.55$ & $14.33\pm0.76$ & $13.83\pm1.04$\\
Handle Pull & $33.00\pm2.78$ & $33.00\pm3.04$ & $29.50\pm0.87$ & $31.83\pm2.57$ & $29.83\pm0.29$\\
Handle Pull Side & $72.00\pm0.87$ & $70.50\pm1.80$ & $72.50\pm0.50$ & $69.83\pm0.29$ & $70.33\pm1.15$\\
Lever Pull & $78.17\pm1.53$ & $76.83\pm3.06$ & $76.83\pm0.29$ & $75.50\pm0.50$ & $75.50\pm0.87$\\
Peg Insert Side & $67.83\pm1.76$ & $62.17\pm3.33$ & $68.17\pm5.06$ & $64.83\pm2.57$ & $64.00\pm0.50$\\
Pick Out Of Hole & $33.50\pm0.87$ & $29.67\pm3.01$ & $28.00\pm3.61$ & $31.67\pm5.35$ & $30.17\pm4.19$\\
Pick Place Wall & $81.17\pm0.76$ & $80.50\pm0.50$ & $79.67\pm1.04$ & $79.67\pm0.76$ & $79.83\pm0.58$\\
Reach Wall & $58.00\pm1.80$ & $55.50\pm3.00$ & $57.17\pm1.53$ & $56.67\pm1.04$ & $54.67\pm0.58$\\
Shelf Place & $61.83\pm4.54$ & $59.67\pm1.89$ & $60.00\pm3.61$ & $60.33\pm1.76$ & $59.83\pm0.58$\\
\bottomrule
\end{tabular}
\end{table}

%% file: tables/supp_mechanism_taskwise.tex
\begin{table}[!htbp]
\centering
\small
\caption{\textbf{Projected-error audit by task.} This is the separate seed-1 mechanism panel. Before and after refer to the coarse proposal and fine output; errors use the same basis and are normalized by $Hd$.}
\label{tab:supp_mechanism_taskwise}
\begin{tabular}{lrrrrrrr}
\toprule
Task & Windows & $P$ before & $P$ after & $Q$ before & $Q$ after & Total before & Total after\\
\midrule
Adroit Door & 100 & 0.12379 & 0.00507 & 0.00962 & 0.00045 & 0.13341 & 0.00552\\
Adroit Hammer & 100 & 0.00810 & 0.00094 & 0.00760 & 0.00035 & 0.01570 & 0.00129\\
Adroit Pen & 100 & 0.27045 & 0.01849 & 0.00558 & 0.00059 & 0.27604 & 0.01908\\
Bin Picking & 200 & 0.00163 & 0.00006 & 0.00385 & 0.00002 & 0.00548 & 0.00008\\
Box Close & 200 & 0.00573 & 0.00042 & 0.00193 & 0.00015 & 0.00766 & 0.00057\\
Button Press & 200 & 0.00150 & 0.00000 & 0.00118 & 0.00000 & 0.00268 & 0.00000\\
Coffee Push & 200 & 0.00697 & 0.00004 & 0.00248 & 0.00000 & 0.00945 & 0.00004\\
Hand Insert & 200 & 0.01040 & 0.00640 & 0.00301 & 0.00062 & 0.01341 & 0.00702\\
Handle Pull & 200 & 0.00642 & 0.00613 & 0.01387 & 0.00526 & 0.02029 & 0.01139\\
Handle Pull Side & 200 & 0.00448 & 0.00061 & 0.03412 & 0.00030 & 0.03860 & 0.00091\\
Lever Pull & 200 & 0.00520 & 0.00130 & 0.00170 & 0.00042 & 0.00690 & 0.00171\\
Peg Insert Side & 200 & 0.00419 & 0.00234 & 0.00263 & 0.00067 & 0.00682 & 0.00301\\
Peg Unplug Side & 200 & 0.00184 & 0.00015 & 0.00136 & 0.00001 & 0.00320 & 0.00016\\
Pick Out Of Hole & 200 & 0.00396 & 0.00317 & 0.00047 & 0.00052 & 0.00443 & 0.00369\\
Push Back & 200 & 0.01120 & 0.00793 & 0.00186 & 0.00027 & 0.01306 & 0.00820\\
Reach Wall & 200 & 0.00549 & 0.00061 & 0.00078 & 0.00000 & 0.00627 & 0.00061\\
Shelf Place & 200 & 0.15353 & 0.01406 & 0.00351 & 0.00093 & 0.15704 & 0.01499\\
Stick Pull & 200 & 0.06151 & 0.00618 & 0.00219 & 0.00054 & 0.06370 & 0.00672\\
\bottomrule
\end{tabular}
\end{table}